\documentclass{article}

\usepackage[preprint]{neurips_2026}
\usepackage{adjustbox}
\usepackage{wrapfig}
\usepackage{comment}

\usepackage{amsthm}
\usepackage{booktabs}
\usepackage{multirow}
\usepackage{pifont}      % for \ding
\usepackage{xcolor}
\usepackage{colortbl}
\usepackage{hyperref}

\newtheorem{theorem}{Theorem}

\newtheorem{remark}{Remark}

\theoremstyle{definition}
\newtheorem{definition}{Definition}

\usepackage{subcaption}
\usepackage{algorithm}
\usepackage{algpseudocode} % algorithmicx style (recommended)
\usepackage[framemethod=tikz]{mdframed} % pretty framed box

\usepackage[utf8]{inputenc} % allow utf-8 input
\usepackage[T1]{fontenc}    % use 8-bit T1 fonts
\usepackage{hyperref}       % hyperlinks
\usepackage{url}            % simple URL typesetting
\usepackage{booktabs}       % professional-quality tables
\usepackage{amsfonts}       % blackboard math symbols
\usepackage{nicefrac}       % compact symbols for 1/2, etc.
\usepackage{microtype}      % microtypography
\usepackage{xcolor}         % colors

\usepackage{amsmath,amssymb}
\usepackage{multirow}
\makeatletter
\renewcommand\p@subfigure{\thefigure}%
\makeatother

\title{Mixture-of-Chains: Learning Causal Graphs from Human Knowledge}

\author{%
  Yuantao Wei\textsuperscript{*} \\
  University of Washington \\
  Seattle, WA, USA \\
  \texttt{yuantw2@uw.edu}
  \And
  Huiling Liao\textsuperscript{*} \\
  Illinois Institute of Technology \\
  Chicago, IL, USA \\
  \texttt{hliao13@illinoistech.edu}
  \And
  Ryan Feng Lin\textsuperscript{*} \\
  Mississippi State University \\
  Starkville, MS, USA \\
  \texttt{ryanflin@ise.msstate.edu}
  \AND
  Xiaoning Qian \\
  Texas A\&M University \\
  College Station, TX, USA \\
  \texttt{xqian@ece.tamu.edu}
  \And
  Shuai Huang\textsuperscript{\textdagger} \\
  University of Washington \\
  Seattle, WA, USA \\
  \texttt{shuaih@uw.edu}
}

\begin{document}

\maketitle

\begingroup
\renewcommand{\thefootnote}{\fnsymbol{footnote}}
\footnotetext[1]{Equal contribution.}
\footnotetext[2]{Corresponding author.}
\endgroup

\begin{abstract}
Human causal knowledge offers a valuable yet underexplored source of structural information for causal discovery. However, eliciting and using such knowledge can be nontrivial, since causal beliefs are typically heterogeneous across individuals and human judgments can be noisy. Existing methods tend to treat human input as auxiliary constraints or priors, failing to capture the underlying causal structure and frequently yielding unreliable or cyclic graphs. In this paper, we propose \textit{Mixture-of-Chains (MOC)}, a framework for directly learning causal graphs from human causal judgments by modeling them as a mixture of latent causal chains. Each chain represents a coherent pathway within human belief structures, which allows MOC to capture variations across individuals and reasoning contexts. The framework adaptively extracts these chains from noisy inputs and integrates them into a globally consistent causal graph. Experiments on synthetic Bayesian network benchmarks and real human data show that MOC can effectively recover the ground-truth causal structures with strong robustness to input noise and inter-subject variability, supported by the theoretical analysis for recovery conditions. These results suggest that human knowledge can serve not merely as a supplement to data-driven methods, but as a primary source for causal structure learning, and highlight the promise of chain-level modeling for reliable causal discovery. 

\end{abstract}

\section{Introduction}

A fundamental goal of empirical science is to identify the causal relationships governing complex systems. For example, in personalized medicine, clinicians must understand the interplay between genetic markers and treatment responses \cite{sachs2005causal, zhang2022causal}, while in public policy, economists seek to isolate key determinants of socioeconomic mobility \cite{lechner2023causal, finkelstein2020welfare}. Across these domains, moving beyond statistical association to causal understanding is essential. Causal discovery aims to identify the causal relationship among variables, which is commonly represented as a directed acyclic graph (DAG). Historically, the Bayesian Network (BN), a probabilistic graphical model that encodes conditional dependencies via a DAG \cite{pearl1988probabilistic, kitson2023survey, spiegelhalter1993bayesian}, has been a primary framework for such knowledge representation. However, despite decades of research, learning network structure from observational data remains one of the most challenging problems in machine learning and statistics \cite{simon1977causal}.

The difficulty of causal structure learning is multi-dimensional. Computationally, the search space of DAGs grows super-exponentially with the number of variables, and the exact optimization is NP-hard \cite{chickering2002optimal, kitson2023survey, yu2019dag}. Statistically, while observational data can often reveal the ``skeleton" of a graph through conditional independence tests, it is typically unable to distinguish between graphs in the same Markov Equivalence Class (MEC) without additional assumptions or interventional data \cite{pearl2000causality, spirtes2001causation, chickering2002optimal}. In many real-world applications, high-fidelity observational data is further limited by small sample sizes or ethical constraints \cite{chowdhury2023evaluation, vashishtha2025causal, xiao2018optimal}, which drives researchers to increasingly incorporate human domain knowledge as an essential complement for data-driven structure identification \cite{xiao2018optimal, amirkhani2016exploiting, mukherjee2008network}.

Human experts possess mental models derived from years of experience and specialized training, allowing them to hypothesize causal directions that data-driven algorithms might miss \cite{lagnado2021explaining, sloman2015causality}. Traditionally, expert knowledge enters causal discovery as rigid prior constraints, such as whitelisting certain edges or blacklisting others, to narrow the search space for score- or constraint-based algorithms \cite{kitson2023survey, amirkhani2016exploiting, schubert2026integrating, guo2026linear}. Although effective as regularization, these approaches treat expert judgments as auxiliary rather than structured data in their own right. Furthermore, human knowledge is notoriously noisy, heterogeneous, and occasionally self-inconsistent \cite{ohagan2019expert, kleinberg2025causal}, as experts may emphasize distinct causal pathways and disagree on the presence or orientation of edges, making it hard to reconcile their judgments into a consistent causal structure \cite{vashishtha2025causal, bjorkman2025incorporating}.

Ordering-based elicitation protocols present a significant advance in modeling these subjective judgments \cite{xiao2018optimal}. Drawing on rank aggregation and the Bradley-Terry-Luce (BTL) model, these approaches associate each variable in the system with a latent causal potential $\phi(v)$, interpreting a judgment that $u$ causes $v$ as a noisy observation of $\phi(u) > \phi(v)$ \cite{negahban2017rank, xiao2018optimal, vashishtha2025causal}. This formulation provides a mathematically principled bridge between ordinal pairwise comparisons and global DAG structures, naturally enforcing transitivity and avoiding the cyclic instabilities common in edge-wise voting schemes \cite{amirkhani2016exploiting, tatlidil2025comparison}. However, these methods are typically based on a restrictive assumption: all expert judgments are explainable by a single total order over all variables \cite{xiao2018optimal}, which can be challenging to achieve on both formal and cognitive grounds. 
\begin{wrapfigure}{r}{0.48\textwidth}
\includegraphics[width=0.9\linewidth]{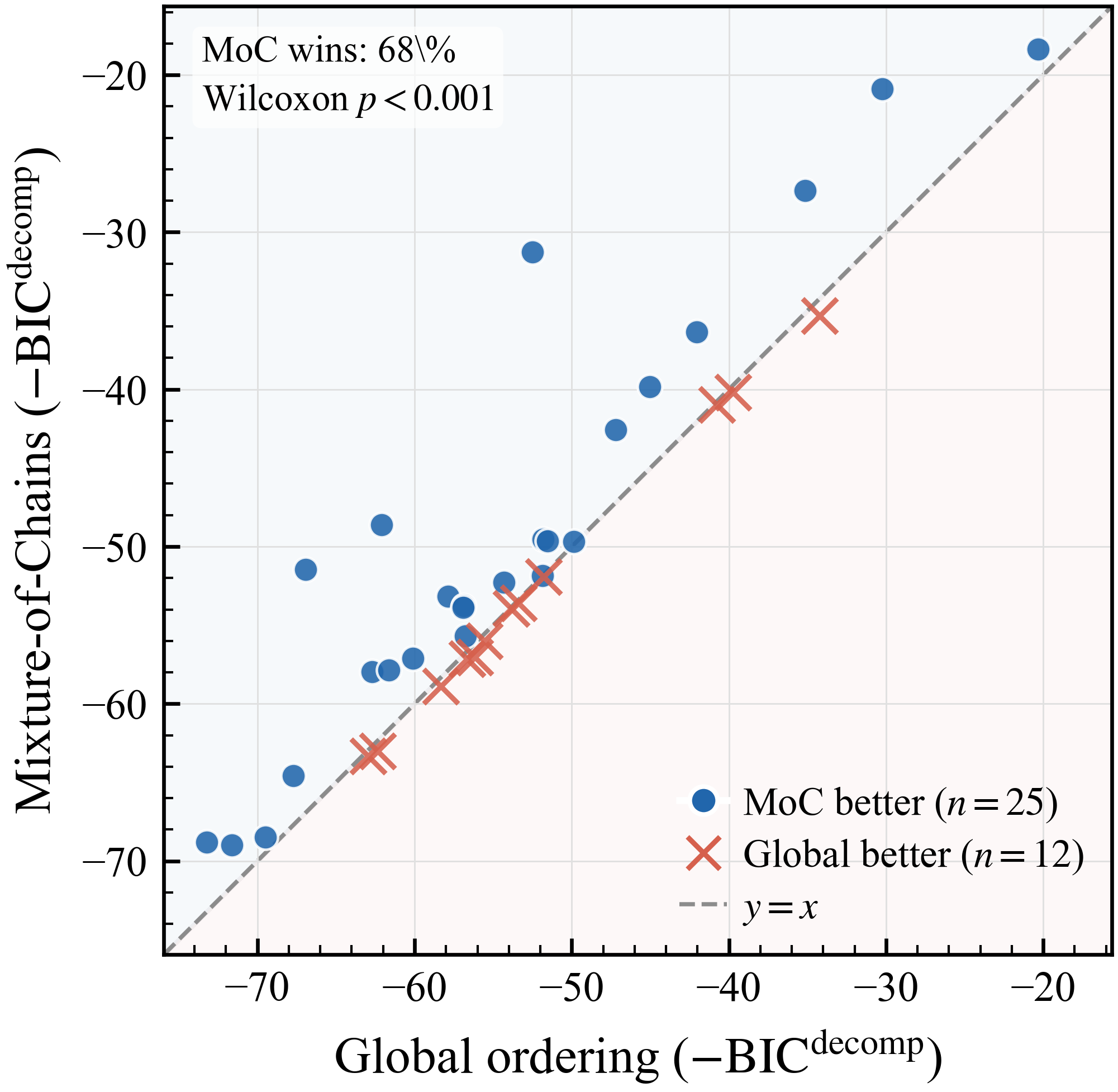}
\caption{Comparison between global ordering and chain-based modeling across experts. Points above the diagonal indicate stronger support for the chain-based representation.}
\vspace{-0.2in}
\label{fig:bic_compare}
\end{wrapfigure}

Evidence from cognitive psychology further suggests that this global ordering can misrepresent how humans reason about causality \cite{sloman2015causality, lagnado2021explaining, rehder2018beyond}. Human causal reasoning is usually characterized by ``local coherence'': individuals often organize their knowledge into discrete mechanistic chains where sequential narratives covers a small subset of variables, and may maintain multiple such narratives that overlap on shared variables but remain distinct in focus \cite{sloman2015causality, lagnado2021explaining}. When a researcher forces these diverse causal components into a single global hierarchy, the resulting model is inherently misspecified, leading to a loss of structural information and decreased accuracy in recovering the true underlying Bayesian network \cite{bjorkman2025incorporating, zilber2023imbalanced}. We illustrate this idea in Figure~\ref{fig:bic_compare} which contrasts two different statistical representations of each expert's judgments in the Asia network study: a \emph{single global linear ordering} and a \emph{chain-restricted mixture-of-chains representation}. The comparison is made using $-\mathrm{BIC}$, where larger values indicate better support after balancing fit and complexity.

These mathematical and cognitive arguments jointly motivate the Mixture-of-Chains (MOC) framework, which reconceptualizes human causal elicitation by modeling judgments as a mixture of latent and sparse causal chains \cite{zilber2023imbalanced}. Each chain in the mixture represents a local pathway which is a maximal directed sequence of edges that admit no direction violations, \textcolor{black}{and is parameterized by node-level potentials}. By admitting multiple chains, MOC captures both the multi-faceted nature of individual reasoning and heterogeneity across experts. The framework is realized through an adaptive sequential discovery process that extracts these latent chains from noisy pairwise ratings of multiple experts, refines their potentials through robust reweighting, and aggregates them into a globally acyclic Bayesian network using a Minimum Weighted Feedback Arc Set (MWFAS) backbone \cite{vahidi2024minimum}. 

Our main \textbf{contributions} are as follows: (i) We introduce a data-driven human elicitation paradigm that treats pairwise human causal ratings as structured observations rather than merely auxiliary constraints or priors. (ii) We propose the \textbf{Mixture-of-Chains (MOC)} framework, which models human judgment as a mixture of latent directed chains to capture coherent local reasoning patterns while overcoming global inconsistency. (iii) We develop the \textbf{MOC-Adaptive} algorithm, which utilizes a robust sequential discovery process to extract latent narratives and aggregates them into a globally acyclic Bayesian network via a MWFAS backbone. (iv) We provide extensive empirical evidence across multiple benchmark networks demonstrating that MOC recovers ground-truth structures with high accuracy and serves as a robust prior for data-driven discovery in low-sample regimes.

\section{Problem Setup}  \label{sec:problem_setup}

\begin{figure*}[!t]
\centering
\includegraphics[width=\textwidth]{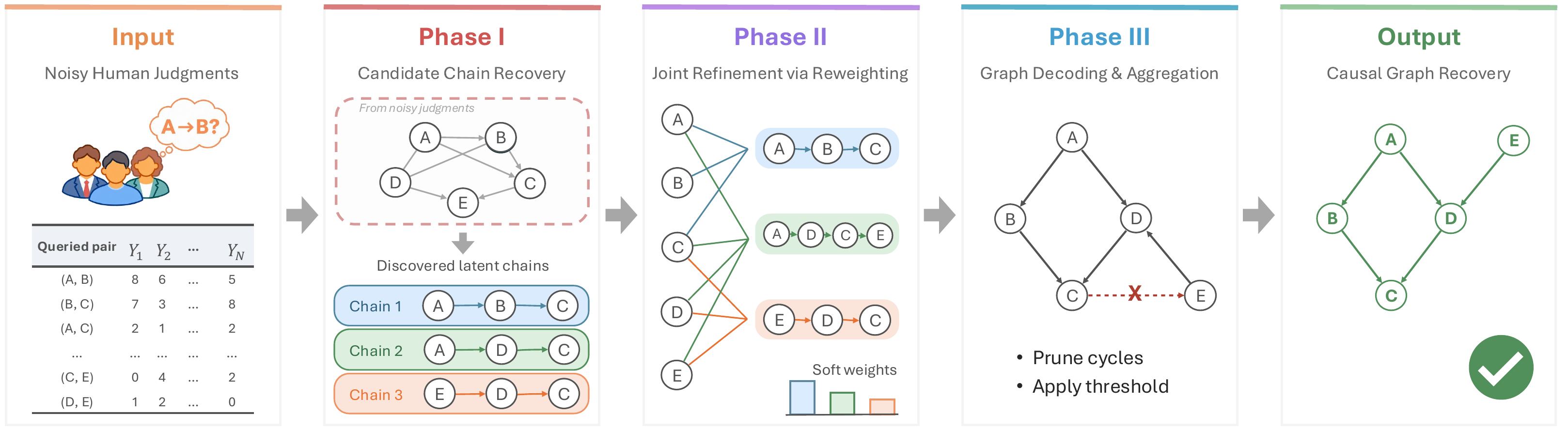}
\caption{Overview of the proposed mixture-of-chains (MOC) framework.} 
\label{fig:MOC_framework}
\vspace{-4pt}
\end{figure*}

We consider the problem of learning a directed acyclic graph (DAG) from human causal knowledge elicited through structured pairwise questions for $u\rightarrow v$ of the form: \emph{Is variable $u$ causally upstream of $v$, and to what extent?} Each response is recorded as a signed numerical score between $[-c, c], c\in \mathbb{R}$, whose sign encodes the perceived upstream--downstream direction and whose magnitude encodes the confidence of the judgment. In particular, a score of zero indicates the absence of a perceived causal relationship between these two variables. Pairwise elicitation is a particularly effective and operationally simple interface for collecting human causal knowledge \cite{amirkhani2016exploiting, tatlidil2025comparison}; moreover, the proposed framework can be extended to accommodate other data elicitation formats. 

Let $G = (V,E)$ denote the DAG of the causal graph of interest, with node set $V$ of size $p = |V|$ and a set of directed edges $E$. Denote $\{(\mathbf{z}_i, y_i)\}_{i = 1}^n$ as the dataset of $n$ elicited pairs where $\mathbf{z}_i \in\mathbb{R}^p$ is a contrast vector encoding the ordered pair $(u_i, v_i)$ with entry $+1$ at position $u_i$ and $-1$ at position $v_i$, and $0$ elsewhere, and $y_i\in\mathbb{R}$ is the corresponding score. Let $\mathbf{Z} = (\mathbf{z}_1^T, \mathbf{z}_2^T,\ldots, \mathbf{z}_n^T) \in \mathbb{R}^{n \times p}$ denote the design matrix with the $i$th row being $\mathbf z_i^\top$, and let $\mathbf Z_{\mathcal A}$ denote the submatrix restricted to rows indexed by $\mathcal A \subseteq \{1, \ldots, n\}$. Following \cite{xiao2018optimal}, we represent causal judgments using \emph{latent causal potentials}. For each node $u \in V$, let $\phi(u)\in\mathbb{R}$ denote the latent causal potential: $u$ being causally upstream of $v$ written as $u \succ v$, is reflected by $\phi(u) > \phi(v)$. A chain $C$ of length $L$ is an ordered sequence of $L$ distinct nodes satisfying $v_1 \succ v_2 \succ\ldots \succ v_L$, where $v_1$ and $v_L$ are the root and leaf nodes, respectively. The causal DAG admits a decomposition into a path cover $\mathcal{C}(G) = \{C_1, \ldots, C_K\}$ that includes all nodes, and each $C_k$ induces an ordered relation set $\mathcal{R}(C_k)$,  
\begin{equation*}
    \mathcal R(C_k)=\{(v_a,v_b):\phi_k(v_a) > \phi_k(v_b), 1\le a<b\le L_k\}, ~ k = 1,\ldots, K, v_a, v_b\in V. 
\end{equation*}
Under the latent potential model, each observed score $y_i$ may reflect one or more recognized chains to a specific pair $(u_i, v_i)$, which can be modeled as a weighted sum of its potential in multiple paths, 
\begin{equation}
y_i=\mathbf z_i^\top \sum_{k = 1}^K 1((u_i, v_i) \in \mathcal{R}(C_k))\cdot w_{k} \cdot \boldsymbol{\phi}_k + \varepsilon_i,
\quad i=1,\dots,n, % 
\label{eq:pairwise_scalar_model}
\end{equation}
where $1(\cdot)$ is the indicator function, $w_k \geq 0$ is the weight assigned to chain $C_k$, and $\boldsymbol{\phi}_k \in \mathbb{R}^p$ is the latent potential vector for $C_k$ with zero-padded entries for nodes not in $C_k$. %$

Given the pairwise elicitation dataset $\mathcal{D}$, the objective of the proposed mixture-of-chains (MOC) framework is to infer a causal DAG $G$ through three phases as shown in Figure \ref{fig:MOC_framework}: (i) \textit{Sequential chain discovery} where chain-specific latent potential vectors $\{\boldsymbol{\phi}_k\}_{k=1}^K, ~ \boldsymbol{\phi}_k\in\mathbb{R}^{p}$ and associated weights $\{W_k\}_{k=1}^K$ are jointly learned, (ii) \textit{Global refinement via reweighting} where all comparisons will be reintroduced and soft responsibilities will be assigned across candidate chains, and (iii) \textit{Graph decoding and aggregation} where a final DAG graph will be generated via aggregating the complete chain decomposition and refined through pruning cycles and thresholding. 

\section{The Mixture-of-Chains (MOC) Causal Graph Learning Framework}
\label{sec:learning_method}
In this section, we present the three phases sequentially of our proposed \text{MOC} framework under formulation \eqref{eq:pairwise_scalar_model}: (i) \textit{Sequential chain discovery}, (ii) \textit{Global refinement by reweighting}, and (iii) \textit{Graph decoding and aggregation}, in Section \ref{sec:phase1_simplified}, \ref{sec:phase2_simplified}, and \ref{sec:phase3_simplified}, respectively. 

\subsection{Phase I: Sequential Chain Discovery}
\label{sec:phase1_simplified}

Phase I is designed for the extraction of latent potential vectors $\{\phi_m\}_{m = 1,\ldots, M}$, which is done greedily by extracting one dominant latent component at a time via estimation and refinement motivated by sequential Mix-IRLS \cite{zilber2023imbalanced}.
In each round $m$, we seek a sparse potential vector $\boldsymbol\phi_m\in\mathbb R^{p}$ that minimizes the residuals over the currently active comparisons indexed by $\mathcal A_m\subseteq \{1,2,\ldots, n\}$. We initialize $\mathcal A_1=\{1,\ldots,n\}$. For $m>1$,
$\mathcal A_m = \{1,\ldots, n\}\setminus \mathcal A_{m-1}$ indexes candidate pairs that have not been well explained by previously extracted $m-1$ components. The estimation process proceeds in two stages. First, the initialization $\boldsymbol\phi_m^{(0)}$ is obtained by solving the $\ell_1$-regularized least-squares problem over $\mathcal A_m$, which encourages sparsity and thereby selects the subset of nodes that actively participate in the current latent belief chain component, 
\begin{equation}
\boldsymbol\phi_m^{(0)} = \arg\min_{\boldsymbol\phi\in\mathbb R^{p}} \left\{ \frac{1}{2}\left\| \mathbf y_{\mathcal A_m}-\mathbf Z_{\mathcal A_m}\boldsymbol\phi \right\|_2^2 +\lambda\|\boldsymbol\phi\|_1 \right\},
\label{eq:phase1_lasso_active}
\end{equation}
where $\lambda>0$ controls the sparsity-fidelity tradeoff. Second, the component is refined via an Iteratively Reweighted Least Squares (IRLS) procedure, which downweights observations with large residuals to promote robustness against noisy or inconsistent comparisons, continuing until convergence or a prescribed maximum number of iterations is reached. More specifically, 
at iteration $t$, the weight assigned to each subject $i \in \mathcal{A}_m$ is constructed based on residuals as 
\begin{equation}\label{eq:phase1_weight_active}
    w_{i,m}^{(t)} = \left(1+\eta\left(r_{i,m}^{(t)}/\bar r_m^{(t)}\right)^2\right)^{-1}, ~ i \in \mathcal{A}_m,
\end{equation}
with $r_{i,m}^{(t)} =y_i-\mathbf z_i^\top \boldsymbol\phi_m^{(t)} $ being the individual residual, $\bar r_m^{(t)} = \mathrm{median}\!\left(\{|r_{i,m}^{(t)}|: i\in\mathcal A_m\}\right)$ being the robust scale,  
and $\eta>0$ controlling the sharpness of the IRLS weighting rule. The larger value of $w_{i,m}^{(t)}$ indicates that the comparison $i$ is better explained by the current component candidate, whereas smaller value shows a poorer fit. The component estimate is then updated by weighted least squares:
\begin{equation}
\boldsymbol\phi_m^{(t+1)} = \arg\min_{\boldsymbol\phi\in\mathbb R^{p}} \sum_{i\in\mathcal A_m} w_{i,m}^{(t)} \left(y_i-\mathbf z_i^\top\boldsymbol\phi\right)^2 = \left(\mathbf Z_{\mathcal A_m}^\top W_m^{(t)} \mathbf Z_{\mathcal A_m}\right)^{\dagger} \mathbf Z_{\mathcal A_m}^\top W_m^{(t)} \mathbf y_{\mathcal A_m}, 
\label{eq:phase1_wls_update}
\end{equation}

with $W_m^{(t)}=\mathrm{diag}\!\bigl(w_{i,m}^{(t)}:i\in\mathcal A_m\bigr)$. Here, $\dagger$ denotes the Moore--Penrose pseudoinverse,
and all least-squares updates select the minimum-Euclidean-norm minimizer. 
Intuitively, if $\boldsymbol{\phi}_m$ is close to some true $\boldsymbol{\phi}_k$, then samples from other components will receive lower weights and the updated estimate \eqref{eq:phase1_wls_update} will be closer to $\boldsymbol{\phi}_k$. 

To obtain a high-confidence estimate, a refinement step will be applied after IRLS iterations, leading to the refined estimate $\boldsymbol\phi_m^{(\mathrm I)}$ and the active set $\mathcal{A}_{m+1}$ for the next component. For some $\rho\ge 1$ as an oversampling parameter,  
we improve the component by ordinary least squares:
\begin{equation}
\boldsymbol\phi_m^{(\mathrm I)} = \arg\min_{\boldsymbol\phi\in\mathbb R^{p}} \sum_{i\in\mathcal G_m} \left(y_i-\mathbf z_i^\top\boldsymbol\phi\right)^2 = \left(\mathbf Z_{\mathcal G_m}^\top \mathbf Z_{\mathcal G_m}\right)^{\dagger} \mathbf Z_{\mathcal G_m}^\top \mathbf y_{\mathcal G_m}.
\label{eq:phase1_ols_refine}
\end{equation}
with $\mathcal G_m = \Bigl\{\text{the comparisons in }\mathcal A_m \text{ with the top }\lceil \rho |V|\rceil  \text{ final weights } w_{i,m} \Bigr\}$. 
The active set is updated by retaining the \emph{poorly} explained comparisons by the current component:
\begin{equation}
\mathcal A_{m+1} = \{\, i\in\mathcal A_m : w_{i,m}\le w_{\rm th}\,\},
\label{eq:phase1_active_update_active}
\end{equation}
where $w_{\rm th}\in(0,1)$ is a pre-specified threshold. The greedy sequential extraction is designed to help expose weaker minority components by peeling off the dominant structure, but it may over-commit some boundary comparisons in early rounds. 
Phase I will be terminated when the active set becomes too small to stably estimate a new component, resulting in components 
$\{\boldsymbol\phi_m^{(\mathrm I)}\}_{m=1}^M$ for Phase II.

\subsection{Phase II: Joint Refinement via Reweighting}
\label{sec:phase2_simplified}
 
Phase II reintroduces \emph{all} comparisons and jointly refines both component responsibilities (i.e., relative weights indicating how well each component explains a given comparison) and component potentials over the full dataset for membership correction and global consistency improvement given that the greedy nature of Phase I may yield ambiguous assignments near component boundaries. 
Given $\{\boldsymbol\phi_m^{(\mathrm {II}, ~0)}\}_{m=1}^M = \{\boldsymbol\phi_m^{(\mathrm I)}\}_{m=1}^M$, we construct the soft responsibilities using inverse-squared residual weighting for comparison $i\in\{1,\ldots, n\}$ and component $m\in\{1,\ldots,M\}$ in iteration $t$ as 
\begin{equation}
W_{i,m}^{(\mathrm{II}, ~t)} = \frac{\left(|r_{i,m}^{(\mathrm{II},~ t-1)}|+\varepsilon\right)^{-2}} {\sum_{\ell=1}^M \left( |r_{i,\ell}^{(\mathrm {II}, ~t-1)} |+\varepsilon\right)^{-2}}, ~ \text{ where }r_{i,m}^{(\mathrm{II}, ~ t-1)} = y_i-\mathbf z_i^\top \boldsymbol\phi_m^{(\mathrm{II}, ~ t-1)}.
\label{eq:phase2_soft_simplified_revised}
\end{equation}
where $\varepsilon>0$ prevents numerical instability. If a comparison can be better explained by component $m$, this component should receive a larger responsibility. To encourage more decisive assignments, we strengthen the responsibilities by retaining the dominant component(s) through hard thresholding for each comparison and denote the resulting edge-level weight matrix with elements being 
\begin{equation}
    W_{\mathrm{hard}, i, m}^{(t)} \propto I\left(W_{i, m}^{(\mathrm{II}, t)} \geq \tau_i\right)\cdot W_{i, m}^{(\mathrm{II}, t)},  \quad  \tau_i = 1/M_i, 
\end{equation}
where $M_i = \#\{\text{Components contain comparison $i$}\}$ for this study. 
However, residual fit alone may still produce unstable memberships when latent belief chains overlap. We therefore impose an additional node-level coherence filter. For each component $m$, let $N_{j,m}^{(t)}\in\{0,1\}$ indicate whether node $j$ is locally coherent under the current potential $\boldsymbol\phi_m^{(\mathrm{II}, ~t-1)}$, in the sense that its potential value is compatible with the upstream/downstream comparisons incident to it. Intuitively, a comparison should receive high responsibility for component $m$ only if its incident nodes are also coherently ordered. % under that component.
Using these node indicators, we define the effective responsibilities
\begin{equation}
\widetilde W_{i,m}^{(t)} = W_{\mathrm{hard},\,i,m}^{(t)} \cdot \mathbb I\!\left\{N_{u_i, m} = 1, N_{v_i, m} = 1\right\}.
\label{eq:phase2_effective_weights}
\end{equation}
If this node-aware filtering causes a component to collapse numerically, we revert to the corresponding edge-level weights to preserve stability. Then component $\boldsymbol\phi_m^{(\mathrm{II}, ~t)}$ is updated by weighted least squares:
\begin{equation}
\boldsymbol\phi_m^{(\mathrm{II}, ~t)} = \left(\mathbf Z^\top \widetilde W_m^{(t)} \mathbf Z\right)^{\dagger} \mathbf Z^\top \widetilde W_m^{(t)} \mathbf y, ~ \text{ with }~\widetilde W_m^{(t)} = \mathrm{diag}\!\bigl(\widetilde W_{1,m}^{(t)},\dots,\widetilde W_{n,m}^{(t)}\bigr).
\label{eq:phase2_mstep_nodeaware_revised}
\end{equation}
Equations~\eqref{eq:phase2_soft_simplified_revised} and~\eqref{eq:phase2_mstep_nodeaware_revised} alternate until convergence or a maximum number of iterations is reached. In practice, this phase acts as a global reassignment mechanism: comparisons that were removed, ignored, or weakly separated in Phase I are reconsidered jointly against all discovered components, allowing boundary cases to migrate to more compatible latent chains.
The refined component-specific score profiles, namely a refined set of component potentials $\{\boldsymbol\phi_m^{(\mathrm{II})}\}_{m=1}^M$ and sharpened sample-component memberships, are then passed to Phase III.

\subsection{Phase III: Graph Decoding and Aggregation}
\label{sec:phase3_simplified}

Each refined potential $\boldsymbol\phi_m^{(\mathrm{II})}$ induces an estimated ordered relation set $\hat{\mathcal{R}}(C_m)$ over its assigned nodes, serving as an estimate of the ground-truth chain relation set $\mathcal{R}(C_m)$. We generate candidate directed edges from adjacent pairs and assign component-wise edge weights via potential differences: 
\begin{equation}
% \begin{aligned}
u, v \text{ are adjacent in }\hat{\mathcal{R}}\text{ and }\delta_m(e= (u,v)) = \phi_{ m}^{(\mathrm{II})}(u) - \phi_{m}^{(\mathrm{II})}(v)> 0 \Rightarrow 
e = (u,v) \in \mathcal{E}_m.
\end{equation}
Aggregating across all components yields a directed weighted graph $G=(V,\mathcal E_{\mathcal H},\delta)$ with
\begin{equation}
\mathcal E_{\mathcal H}=\bigcup_{m=1}^M \mathcal E_m, ~ \text{and aggregated edge weight }\delta(e =(u,v))=\sum_{m=1}^M \mathbb I\{e\in\mathcal E_m\}\,\delta_m(e).
\label{eq:phase3_agg_simplified}
\end{equation}
If both $u \rightarrow v$ and $v \rightarrow u$ appear after aggregation, edge $e$ with the higher weight $\delta(e)$ will remain.

\paragraph{MWFAS Backbone and Acyclic Augmentation. }
The aggregated edge weights $\delta(u,v)$ reflect the cumulative potential differences across all components that support the direction $u \rightarrow v$, and thus serve as a natural measure of confidence in each candidate edge. This weighted structure aligns directly with the objective of the Minimum Weighted Feedback Arc Set (MWFAS) problem \cite{vahidi2024minimum} which seeks to remove a minimum-weight subset of edges to render the graph acyclic. The graph $G$ is then decoded into a DAG through MWFAS heuristic. While $G$ contains a directed cycle $C$, we compute $\Delta(C)=\min_{(u,v)\in C} \delta(u,v)$, subtract \(\Delta(C)\) from every edge in the cycle, and remove the edges whose weights become zero. This process is repeated until no cycle remains. In order to recover strong edges whenever possible, the removed edges are then sorted in descending order of their original weights and greedily reinserted, provided that each insertion does not create a cycle.

\begin{remark} \textbf{MOC} involves a small number of hyperparameters, including $\lambda$, $w_{\rm th}$, and $\eta$, and is empirically robust to fixed default settings across networks. The default choices and the corresponding sensitivity analyses are reported in Section~\ref{sec:experiments} and Appendix~\ref{app:implementation}.
\end{remark}

\section{Simulation Experiments}\label{sec:experiments}

In this section, we evaluate our methodology on seven Bayesian networks widely adopted in the literature, including Asia~\citep{lauritzen1988local}, Road Safety~\citep{hassall2019facilitating}, Hip Fracture~\citep{caillet2015hip}, Survey~\citep{scutari2019learns}, Alzheimer~\citep{abdulaal2024causal}, COVID-19 \citep{mascaro2023modeling} and Insurance~\citep{binder1997adaptive}. A complete summary of the networks is provided in Table~\ref{tab:networks}.

\subsection{Experimental Setup}\label{sec:setup}

\paragraph{Data Generation. }\label{sec:data-generation}

% \textcolor{blue}{can shrink if no page, move to the appendix}
Synthetic pairwise ratings are generated from the mixture model in Equation~\eqref{eq:pairwise_scalar_model}. For each ground-truth network, we construct $K$ causal chains corresponding to directed paths in the true DAG. Each chain $k$ is associated with a potential vector $\boldsymbol{\phi}_k \in \mathbb{R}^p$, where potentials decrease monotonically along the chain and are set to zero for nodes outside the chain.
For each ordered pair $(u,v)$ evaluated by chain $k$, the raw score is $y_{u,v}^{(k)} = \phi_{k}(u) - \phi_{k}(v)$. To match human rating scales, raw scores are linearly rescaled to $[-10,10]$ by
\begin{equation}
\tilde y_{u,v}^{(k)}
=
\mathbb{I}\{y_{u,v}^{(k)}>0\}
\,10\frac{y_{u,v}^{(k)}}{\max\{y_{i,j}^{(k)}:y_{i,j}^{(k)}>0\}}
+
\mathbb{I}\{y_{u,v}^{(k)}<0\}
\,10\frac{y_{u,v}^{(k)}}{\left|\min\{y_{i,j}^{(k)}:y_{i,j}^{(k)}<0\}\right|}
\label{eq:score_normalization}
\end{equation}
followed by rounding to the nearest integer. The two indicators separate positive and negative scores, while zero raw scores remain zero. 
If a pair appears in multiple chains, its final score is obtained by averaging across chains; uncovered pairs receive a score of zero.

\paragraph{Evaluation Metrics. }\label{sec:metrics}

We evaluate structure recovery using both ordering-level and edge-level metrics. At the ordering-level, we report \emph{$D_{\text{top}}$}~\citep{vashishtha2025causal}, which is minimized for correct effect estimation and equals zero when the estimated order is a valid topological order, thereby guaranteeing the correct backdoor adjustment set. At the edge-level, we report \emph{Precision} and \emph{False Positive Rate} (FPR). For overall structural accuracy, we compute the \emph{Structural Hamming Distance} (SHD)\citep{tsamardinos2006max}. Detailed definitions of all metrics are provided in Appendix~\ref{app:metrics}.

\subsection{Evaluation Results}
\label{subsec:single-expert-results}

\definecolor{colorTrueEdge}{HTML}{000000}
\definecolor{colorSpuriousEdge}{HTML}{00B0F0}
\definecolor{colorReversedEdge}{HTML}{FF0000}

The following results evaluate two complementary aspects of the \textbf{MOC} framework: recovering latent causal orderings and learning accurate graph structures, as
% These goals are related but not identical. 
a method may recover a plausible order while adding spurious edges, or learn a sparse graph that misses the causal order. Therefore, we compare the proposed method against four strong state-of-the-art baselines on both dimensions under various noise levels: Bradley--Terry (BT)~\citep{hunter2004mm}, Rank Centrality (RC)~\citep{negahban2012iterative}, Minimum Feedback Arc Set Ranking (MFAS)~\citep{vahidi2024minimum} and TSPRank~\citep{li2025tsprank}. 
%To ensure a fair comparison, that fully exploits the information contained in human ratings, 
We incorporate the information of rating scores into both the BT and RC methods. Detailed derivations are provided in Appendix~\ref{sec:RC} and ~\ref{sec:BT}.

\begin{figure}[!h]
    \centering

    \begin{minipage}{0.95\linewidth}
        \centering
        \begin{minipage}[b]{0.18\linewidth}
            \centering
            \includegraphics[width=0.75\linewidth]{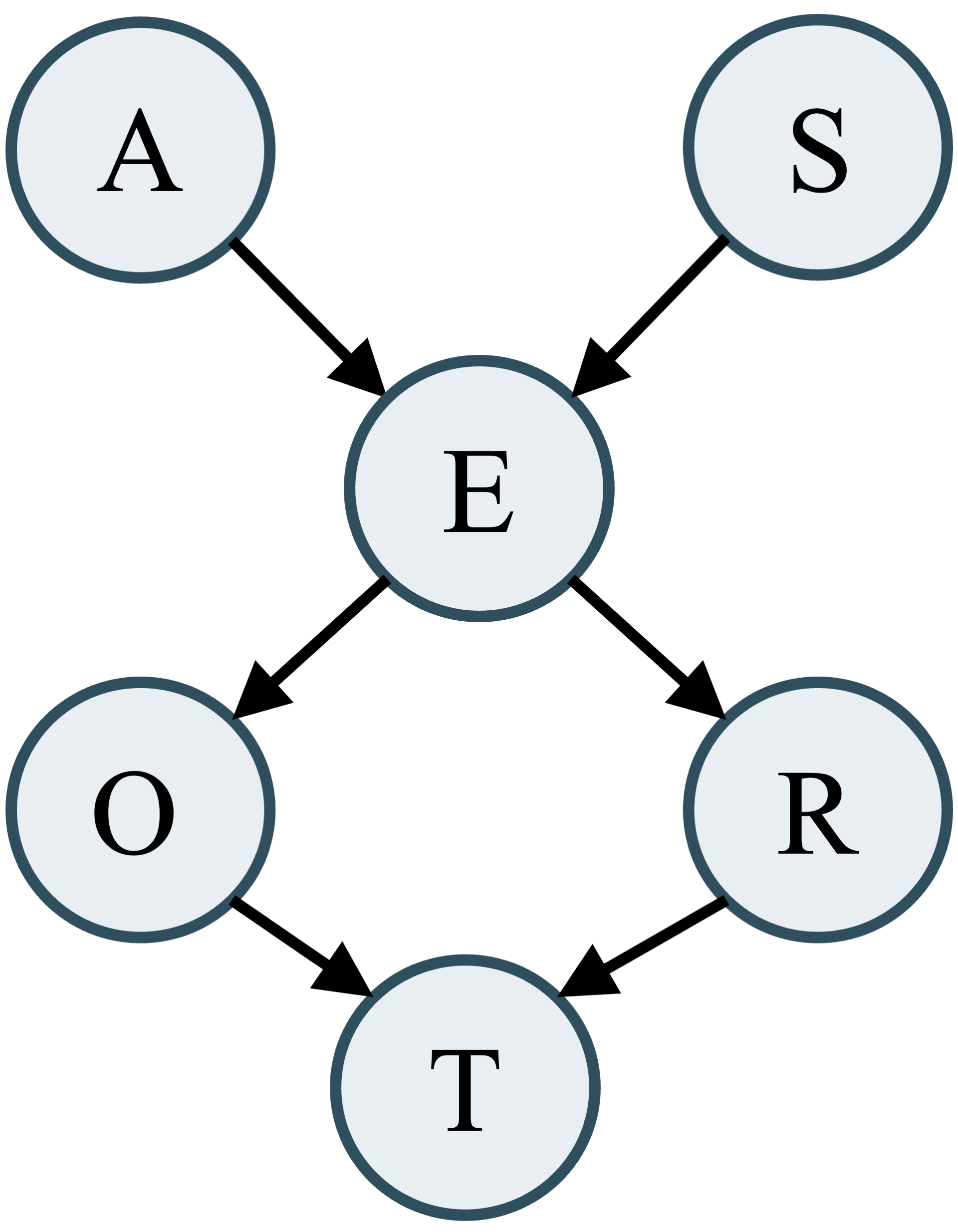}\par
            {\small (a) Ground Truth}
        \end{minipage}
        \hfill
        \begin{minipage}[b]{0.18\linewidth}
            \centering
            \includegraphics[width=0.75\linewidth]{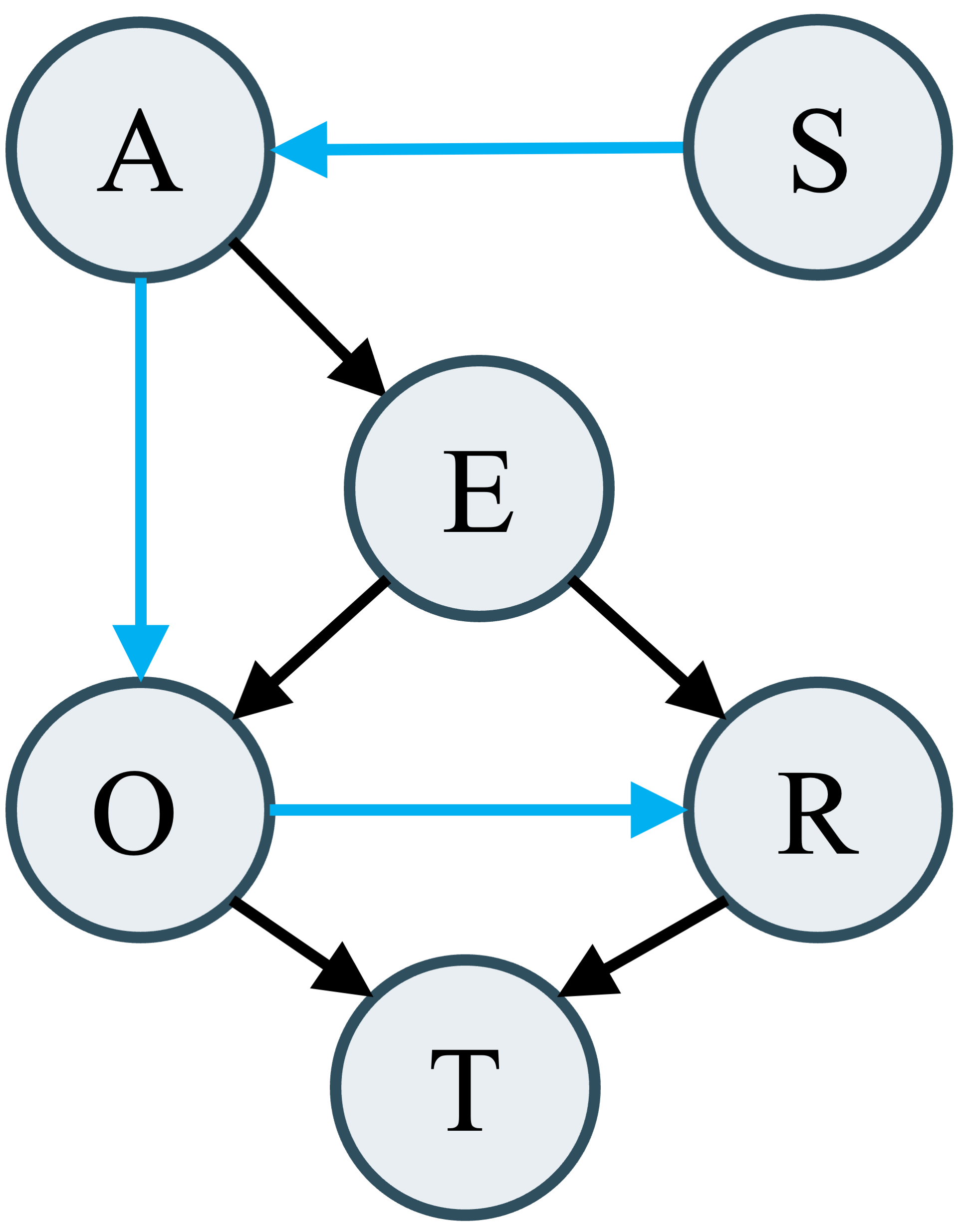}\par
            {\small (b) MOC}
        \end{minipage}
        \hfill
        \begin{minipage}[b]{0.18\linewidth}
            \centering
            \includegraphics[width=0.75\linewidth]{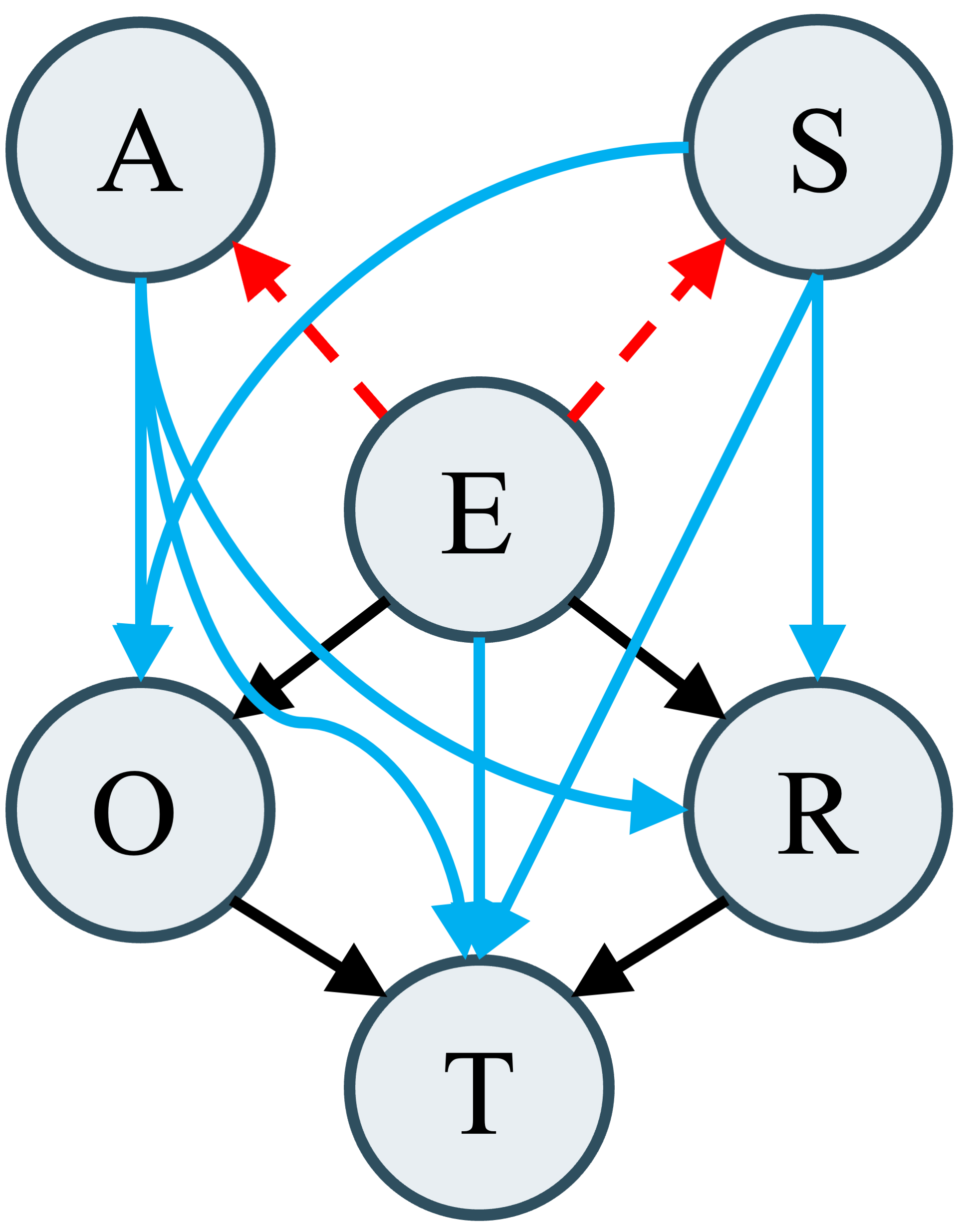}\par
            {\small (c) RC}
        \end{minipage}
        \hfill
        \begin{minipage}[b]{0.18\linewidth}
            \centering
            \includegraphics[width=0.75\linewidth]{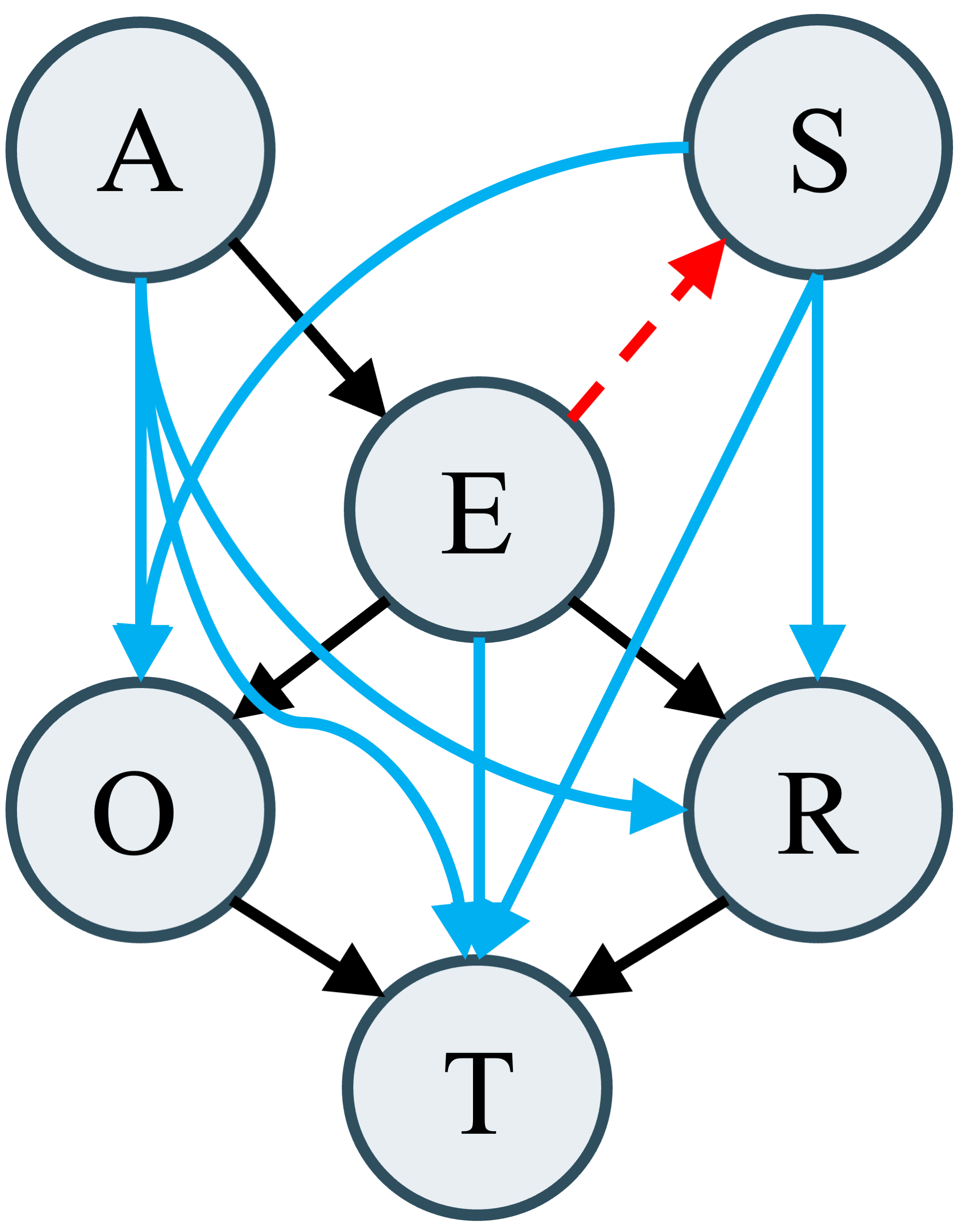}\par
            {\small (d) MFAS}
        \end{minipage}

    \end{minipage}

    \caption{Recovered graphs on the \textbf{Survey} network~\citep{scutari2021bayesian}. Edge colors: \textcolor{colorTrueEdge}{True}, \textcolor{colorSpuriousEdge}{Spurious}, and \textcolor{colorReversedEdge}{Reversed}.}
    \label{fig:visualization_bngraph}
    \vspace{-4mm}
\end{figure}

We first examine the learned graph structures qualitatively. Figure~\ref{fig:visualization_bngraph} shows the recovered graphs on the Survey network~\citep{scutari2021bayesian}. Compared with RC and MFAS, MOC recovers a much sparser graph while preserving the main causal relations. The baselines introduce many additional edges, resulting in denser structures and a higher risk of false positives. This comparison suggests that the chain-level representation used by MOC helps not only with ordering recovery, but also with controlling structural overfitting when decoding the final graph.
To complement the qualitative comparison, we further assess noise robustness on the Asia network. 
We calibrate the noise range using the empirical variability observed in the real human data. 
Specifically, we estimate the variance of the collected human scores and set the maximum noise level to $\sigma=4$, which corresponds to a realistic level of disagreement among respondents, the details of real-world experiment can be found in Section~\ref{sec:real_exper}.

\begin{table*}[!h]
\centering
\caption{Performance comparison across graph level (noise = 0).
Best result per metric and network.
Dtop~$\downarrow$, SHD~$\downarrow$, Precision~$\uparrow$, FPR~$\downarrow$.}
\label{tab:results_MWFAS}
\footnotesize
\setlength{\tabcolsep}{3pt}
\renewcommand{\arraystretch}{1.15}
\resizebox{\textwidth}{!}{%
\begin{tabular}{cl *{5}{cccc}}
\toprule
& \textbf{Method}
  & \multicolumn{4}{c}{\textbf{Asia}}
  & \multicolumn{4}{c}{\textbf{Road Safety}}
  & \multicolumn{4}{c}{\textbf{Hip Fracture}}
  & \multicolumn{4}{c}{\textbf{Alzheimer}}
  & \multicolumn{4}{c}{\textbf{Insurance}} \\
\cmidrule(lr){3-6}
\cmidrule(lr){7-10}
\cmidrule(lr){11-14}
\cmidrule(lr){15-18}
\cmidrule(lr){19-22}
&
  & Dtop & SHD & Prec. & FPR
  & Dtop & SHD & Prec. & FPR
  & Dtop & SHD & Prec. & FPR
  & Dtop & SHD & Prec. & FPR
  & Dtop & SHD & Prec. & FPR \\
\midrule

& RC-Score
  & 2 & 12 & 0.333 & 0.429 
  & 3 & 17 & 0.320 & 0.487
  & 1 & 20 & 0.474 & 0.351
  & 6 & 18 & 0.419 & 0.419
  & 2 & 123 & 0.257 & 0.429\\

& BT-Score
  & 0 & 10 & 0.444 & 0.357
  & 0 & 14 & 0.440 & 0.359
  & 0 & 19 & 0.500 & 0.333
  & 0 & \textbf{12} & 0.613 & 0.279
  & 0 & 123 & 0.269 & 0.422\\

& TSPRank
  & 2 & 12 & 0.333 & 0.429
  & 4 & 18 & 0.280 & 0.462
  & 6 & 25 & 0.342 & 0.439
  & 12 & 20 & 0.355 & 0.465
  & 21 & 144 & 0.144 & 0.495\\

& MFAS
  & 1 & 11 & 0.500 & 0.107
  & \textbf{0} & 14 & 0.440 & 0.359
  & \textbf{0} & 19 & 0.500 & 0.333
  & 9 & 20 & 0.387 & 0.442
  & \textbf{0} & 123 & 0.269 & 0.422\\

& \textbf{MOC-MWFAS}
  & \textbf{0} & \textbf{7} & \textbf{0.625} & \textbf{0.063}
  & 1 & \textbf{10} & \textbf{0.500} & \textbf{0.083}
  & 1 & \textbf{17} & \textbf{0.556} & \textbf{0.071}
  & \textbf{0} & 16 & \textbf{0.64} & \textbf{0.044}
  & 10 & \textbf{66} & \textbf{0.309} & \textbf{0.058}
 \\

\bottomrule
\end{tabular}%
}
\end{table*}

Additional results on more Bayesian networks are reported in the supplementary material and show the same overall pattern as Table~\ref{tab:results_MWFAS}. In particular, MOC performs best under low-noise settings across all tested networks, confirming that chain-level modeling can recover causal structure effectively when human input is sufficiently consistent, while remaining robust as the ratings become noisier.

\begin{figure*}[h!]
    \centering
    \includegraphics[width=0.85\linewidth]{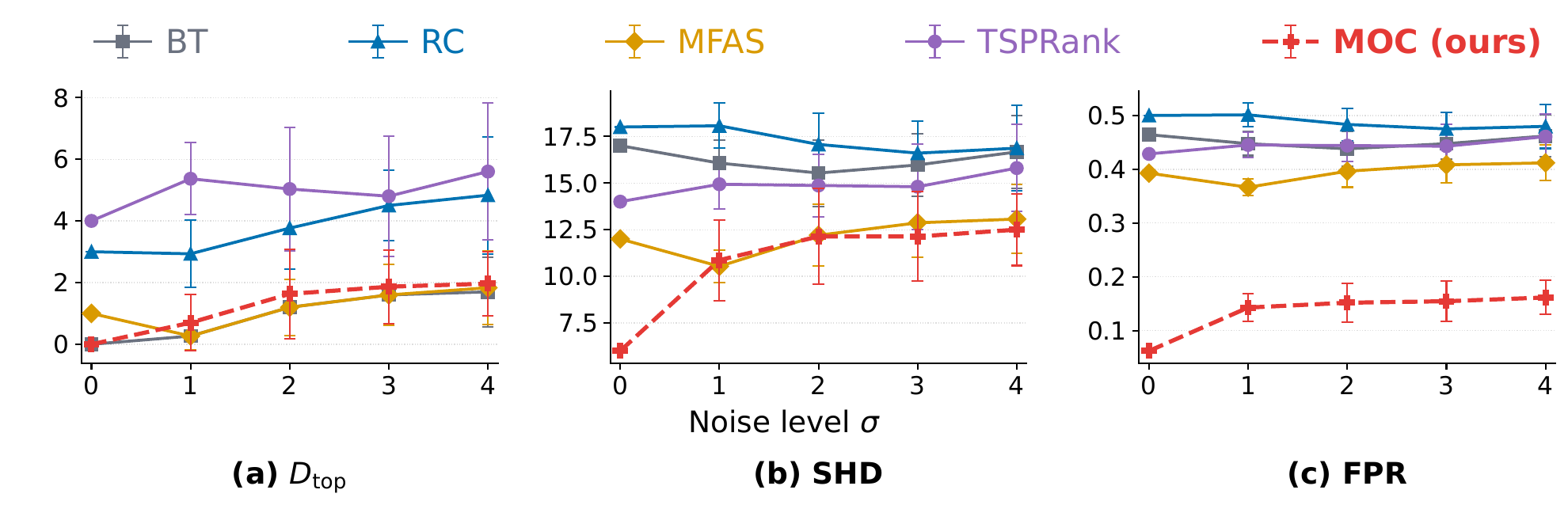}
    \caption{Noise robustness on the Asia network, with the noise level $\sigma \in \{0, 1, 2, 3, 4\}$.}
    \label{fig:five_methods_metrics}   \vspace{-4pt}
\end{figure*}

Within this empirically grounded noise range, Figure~\ref{fig:five_methods_metrics} shows that MOC remains stable as the ratings become noisier. Across noise levels, MOC achieves the best or near-best performance in both $D_{\mathrm{top}}$ and SHD, indicating that it recovers the latent causal ordering and the final graph structure more accurately than the baselines. In the meanwhile, MOC is capable of maintaining a substantially lower FPR throughout, showing that it is less prone to introducing spurious causal edges when human judgments are noisy. Next, we examine how each phase of MOC is responsible for these gains.

\subsection{Ablation Study}

To clarify the roles of the three phases, we compare six configurations that vary the use of P1 (component discovery), P2 (component refinement), and P3 (DAG decoding) and summarize the results in Table~\ref{tab:ablation_clean_inline}. It shows that Phase II reduces SHD and FPR across all three networks in the setting of $\sigma=0$, whereas component discovery alone does not consistently improve over global ordering. Given refined components, Phase III matches greedy decoding on Asia and Alzheimer and performs slightly worse on Insurance. These results support component refinement as the main source of improvement, while Full MOC's weaker performance than global ordering on Insurance remains a limitation due to the increasing difficulty of posterior concentration for a larger graph.

\begin{wraptable}{r}{0.52\textwidth}
\centering
\caption{Ablation results under
$\sigma=0$. Each configuration is evaluated once in the deterministic setting.}
\label{tab:ablation_clean_inline}

\begingroup
\fontsize{7pt}{6pt}\selectfont
\setlength{\tabcolsep}{2.5pt}
\renewcommand{\arraystretch}{1.15}

\begin{adjustbox}{max width=\linewidth}
\begin{tabular}{@{}lcccccc@{}}
\toprule
\multirow{2}{*}{Method}
& \multicolumn{2}{c}{Asia}
& \multicolumn{2}{c}{Alzheimer}
& \multicolumn{2}{c}{Insurance} \\
\cmidrule(lr){2-3}
\cmidrule(lr){4-5}
\cmidrule(lr){6-7}
& SHD $\downarrow$ & FPR $\downarrow$
& SHD $\downarrow$ & FPR $\downarrow$
& SHD $\downarrow$ & FPR $\downarrow$ \\
\midrule

Full MOC
& $7$  & $0.083$
& $16$ & $0.044$
& $66$ & $0.058$ \\

GO+Greedy
& $11$ & $0.104$
& $24$ & $0.077$
& $64$ & $0.030$ \\

P1+Greedy
& $12$  & $0.125$
& $23$  & $0.099$
& $120$ & $0.134$ \\

P1+P2+Greedy
& $7$  & $0.083$
& $16$ & $0.044$
& $65$ & $0.056$ \\

P1+P3
& $12$  & $0.125$
& $23$  & $0.099$
& $118$ & $0.130$ \\

GO+P3
& $11$ & $0.104$
& $24$ & $0.077$
& $64$ & $0.030$ \\

\bottomrule
\end{tabular}
\end{adjustbox}

\par\smallskip
\raggedright
\textit{Notes:}
P1, P2, P3 denote Phase I, II, III, respectively. GO denotes global ordering without component information. Full MOC consists of P1, P2, P3.
\par
\endgroup
\end{wraptable}

To examine sensitivity to the rating-generation assumption, we also evaluate Asia under two more alternative generation mechanisms. 
MOC maintains the robust performance both in SHD and FPR across these alternative mechanisms. These results extend the evaluation beyond the chain-based generator. Because the ranking baselines produce dense graphs in this setting, the observed advantage primarily concerns sparse graph recovery under the evaluated decoding procedures. The detailed generation methods and results can be found in Appendix~\ref{sub:alt_method} and \ref{sub:add_exp}.

\subsection{MOC Priors for Observational Causal Discovery}
\label{subsec:obs_exper}
 
While Section~\ref{subsec:single-expert-results} evaluates the reliability of the MOC-derived graph itself, this section examines its value as prior knowledge for observational structure learning, particularly when observational data are limited or weakly informative. For each base learner, we compare three matched settings: observational data only (Obs), observational data with the MOC-derived prior (+Ours), and observational data with a random prior under the same budget (+Rand). This comparison tests whether the MOC prior improves over Obs and whether any gain comes from informative knowledge rather than simply adding constraints. Implementation details and additional results are provided in Appendix~\ref{sec:obs_experiment} and \ref{sec:add_exper}.

As shown in Table~\ref{tab:cont_metrics_select}, across the three benchmark networks and five base learners, adding the MOC-derived prior generally improves structure recovery relative to the observation-only baseline. By contrast, the matched random-prior setting does not yield comparable gains and, in several cases, worsens performance. This pattern suggests that the improvements are due to the information contained in the recovered prior, rather than simply to the presence of additional prior constraints. More specifically, on Asia, the MOC prior improves most metrics across base learners, while the weaker performance of +Rand supports the value of the recovered structural information. On the larger Insurance network, gains in ordering and recall are accompanied by additional false positives for some learners, limiting overall recovery. This pattern is consistent with the component errors discussed in Section~\ref{subsec:component-analysis}: post-estimation projection propagates erroneous prior edges, whereas score-based incorporation allows observational evidence to override them.

\begin{table*}[htbp]
\centering
\caption{Continuous-data causal discovery with observational data (Obs), MOC priors (+Ours), and matched random priors (+Rand). Mean $\pm$ SE over 30 trials ($N=50$); \textbf{bold} indicates the best mean.}
\label{tab:cont_metrics_select}
\fontsize{7pt}{8pt}\selectfont
\setlength{\tabcolsep}{2.2pt}
\renewcommand{\arraystretch}{0.95}
\begin{adjustbox}{width=0.95\textwidth}
\begin{tabular}{ll ccc ccc ccc}
\toprule
\multirow{2}{*}{\textbf{Dataset}}
& \multirow{2}{*}{\textbf{Algorithm}}
& \multicolumn{3}{c}{\textbf{Dtop $\downarrow$}}
& \multicolumn{3}{c}{\textbf{SHD $\downarrow$}}
& \multicolumn{3}{c}{\textbf{FPR $\downarrow$}} \\
\cmidrule(lr){3-5}
\cmidrule(lr){6-8}
\cmidrule(lr){9-11}
& & Obs & +Ours & +Rand
& Obs & +Ours & +Rand
& Obs & +Ours & +Rand \\
\midrule

% ===== Asia =====
\multirow{5}{*}{\textbf{Asia}}
& NOTEARS
& $5.73 \pm 0.1$ & $\mathbf{2.53 \pm 0.1}$ & $3.97 \pm 0.2$
& $12.27 \pm 0.3$ & $\mathbf{6.73 \pm 0.2}$ & $16.33 \pm 0.5$
& $0.13 \pm 0.00$ & $\mathbf{0.11 \pm 0.00}$ & $0.23 \pm 0.01$ \\
& CAM-UV
& $4.40 \pm 0.3$ & $\mathbf{1.93 \pm 0.2}$ & $4.13 \pm 0.2$
& $10.87 \pm 0.6$ & $\mathbf{7.90 \pm 0.3}$ & $15.63 \pm 0.7$
& $\mathbf{0.09 \pm 0.01}$ & $0.11 \pm 0.01$ & $0.21 \pm 0.01$ \\
& GES
& $2.97 \pm 0.3$ & $\mathbf{1.03 \pm 0.2}$ & $3.23 \pm 0.3$
& $8.30 \pm 0.6$ & $\mathbf{3.93 \pm 0.6}$ & $9.20 \pm 0.6$
& $0.10 \pm 0.01$ & $\mathbf{0.05 \pm 0.01}$ & $0.11 \pm 0.01$ \\
& HC
& $3.30 \pm 0.3$ & $\mathbf{1.17 \pm 0.2}$ & $3.37 \pm 0.3$
& $8.80 \pm 0.5$ & $\mathbf{4.20 \pm 0.5}$ & $9.63 \pm 0.6$
& $0.10 \pm 0.01$ & $\mathbf{0.06 \pm 0.01}$ & $0.12 \pm 0.01$ \\
& DAG-GNN
& $4.70 \pm 0.3$ & $\mathbf{2.77 \pm 0.2}$ & $3.77 \pm 0.2$
& $14.23 \pm 0.6$ & $\mathbf{8.93 \pm 0.3}$ & $17.87 \pm 0.6$
& $0.18 \pm 0.01$ & $\mathbf{0.15 \pm 0.01}$ & $0.26 \pm 0.01$ \\
\midrule

% ===== Alzheimer =====
\multirow{5}{*}{\textbf{Alzheimer}}
& NOTEARS
& $12.97 \pm 0.3$ & $\mathbf{4.37 \pm 0.2}$ & $9.63 \pm 0.5$
& $27.87 \pm 0.4$ & $\mathbf{15.20 \pm 0.3}$ & $37.87 \pm 0.7$
& $0.05 \pm 0.00$ & $\mathbf{0.05 \pm 0.00}$ & $0.11 \pm 0.00$ \\
& CAM-UV
& $8.83 \pm 0.3$ & $\mathbf{2.43 \pm 0.2}$ & $9.00 \pm 0.5$
& $28.37 \pm 0.6$ & $\mathbf{14.03 \pm 0.4}$ & $38.20 \pm 0.8$
& $\mathbf{0.04 \pm 0.00}$ & $0.04 \pm 0.00$ & $0.10 \pm 0.00$ \\
& GES
& $8.77 \pm 0.4$ & $\mathbf{3.87 \pm 0.5}$ & $8.70 \pm 0.5$
& $30.63 \pm 1.2$ & $\mathbf{16.33 \pm 1.4}$ & $31.83 \pm 1.4$
& $0.10 \pm 0.00$ & $\mathbf{0.06 \pm 0.00}$ & $0.10 \pm 0.00$ \\
& HC
& $8.80 \pm 0.4$ & $\mathbf{3.90 \pm 0.5}$ & $8.97 \pm 0.5$
& $33.03 \pm 1.3$ & $\mathbf{16.53 \pm 1.4}$ & $33.23 \pm 1.4$
& $0.11 \pm 0.00$ & $\mathbf{0.06 \pm 0.00}$ & $0.11 \pm 0.00$ \\
& DAG-GNN
& $16.43 \pm 0.4$ & $\mathbf{6.03 \pm 0.4}$ & $11.87 \pm 0.5$
& $53.63 \pm 1.9$ & $\mathbf{30.60 \pm 2.2}$ & $58.60 \pm 1.8$
& $0.18 \pm 0.01$ & $\mathbf{0.13 \pm 0.01}$ & $0.21 \pm 0.01$ \\
\midrule

% ===== Insurance =====
\multirow{5}{*}{\textbf{Insurance}}
& NOTEARS
& $30.47 \pm 0.5$ & $\mathbf{21.13 \pm 0.3}$ & $29.03 \pm 0.7$
& $\mathbf{62.27 \pm 0.7}$ & $79.57 \pm 0.7$ & $84.43 \pm 1.2$
& $\mathbf{0.03 \pm 0.00}$ & $0.08 \pm 0.00$ & $0.07 \pm 0.00$ \\
& CAM-UV
& $25.87 \pm 0.6$ & $\mathbf{20.57 \pm 0.4}$ & $26.57 \pm 0.6$
& $\mathbf{69.40 \pm 0.8}$ & $86.63 \pm 0.6$ & $91.10 \pm 1.3$
& $\mathbf{0.04 \pm 0.00}$ & $0.08 \pm 0.00$ & $0.07 \pm 0.00$ \\
& GES
& $\mathbf{22.03 \pm 0.8}$ & $22.37 \pm 0.9$ & $22.07 \pm 0.8$
& $84.70 \pm 1.5$ & $\mathbf{83.33 \pm 2.0}$ & $84.70 \pm 1.5$
& $0.08 \pm 0.00$ & $\mathbf{0.08 \pm 0.00}$ & $0.08 \pm 0.00$ \\
& HC
& $21.60 \pm 0.9$ & $\mathbf{21.40 \pm 0.9}$ & $21.53 \pm 0.8$
& $86.30 \pm 2.4$ & $\mathbf{84.83 \pm 1.9}$ & $87.67 \pm 2.1$
& $0.09 \pm 0.00$ & $\mathbf{0.09 \pm 0.00}$ & $0.09 \pm 0.00$ \\
& DAG-GNN
& $29.27 \pm 0.6$ & $\mathbf{23.40 \pm 0.6}$ & $29.43 \pm 0.7$
& $\mathbf{77.50 \pm 2.1}$ & $94.90 \pm 1.9$ & $100.27 \pm 1.7$
& $\mathbf{0.05 \pm 0.00}$ & $0.10 \pm 0.00$ & $0.09 \pm 0.00$ \\

\bottomrule
\end{tabular}
\end{adjustbox}
\vspace{-4pt}
\end{table*}

\subsection{Component Recovery on the Bayesian Networks and future work}
\label{subsec:component-analysis}

To examine how intermediate component recovery relates to final DAG accuracy, we analyze the refined Phase-II components in a noise-free run. The diagnostics suggest that MOC recovers coherent local causal paths on the smaller Alzheimer network, while component mixing and skipped intermediate variables hinder direct-edge recovery on the larger Insurance network.
The longest common subsequence (LCS) coverage measures the fraction of a candidate path retained in its longest order-preserving match to a reference path. On Alzheimer, the three components achieve $75$--$100\%$ best-path LCS coverage and $68.8\%$ candidate-edge agreement. 
On Insurance, the eleven recovered components more often mix branches and skip intermediate variables; candidate-edge agreement falls to $25.0\%$, explaining the weaker final recovery. This benchmark also challenges the baselines, whose precision ranges from $0.144$ to $0.269$, though MOC retains lower SHD as shown in Table~\ref{tab:results_MWFAS}. Detailed diagnostics and visualizations are provided in Appendix~\ref{app:component-recovery}. These results support the use of local orderings for DAG assembly without forcing all variables into a single chain.

Future work will focus on splitting mixed components using membership stability under resampled judgments, querying direct versus mediated influence, and weighting soft priors by edge stability. Evaluation should measure both final-DAG accuracy and component-level path alignment across network sizes and branching structures.

\section{Real-World Experiments}
\label{sec:real_exper}

In what follows, we evaluate the performance of MOC through an ongoing data collection effort, in which human participants provide pairwise causal assessments for variables drawn from established Bayesian networks. The primary case study focuses on the Asia network, where each participant independently rated the perceived causal direction and strength for queried variable pairs. Unlike the synthetic ratings in Section~\ref{sec:setup}, these responses are generated by human participants rather than by the assumed chain-based rating model. This setting therefore provides a practical test of whether MOC remains useful when judgments may reflect indirect causal associations and variable pairwise beliefs. The human study was formally reviewed under our institution's IRB procedures and was determined by the institutional review board as IRB-exempt human-subjects research. This determination was based on the minimal-risk and anonymous survey design, with no sensitive or personally identifiable information collected. A total of 37 participants were recruited for Asia network questionnaire, and each completed the full set of pairwise comparisons. Additional network results and detailed background information are provided in Appendix~\ref{sec:add_exper} and \ref{sec:human}, respectively.

\subsection{Internal Consistency of Individual Judgments}

\begin{figure}[hbtp]
\centering
\begin{subfigure}{0.32\linewidth}
    \centering
    \includegraphics[width=\linewidth]{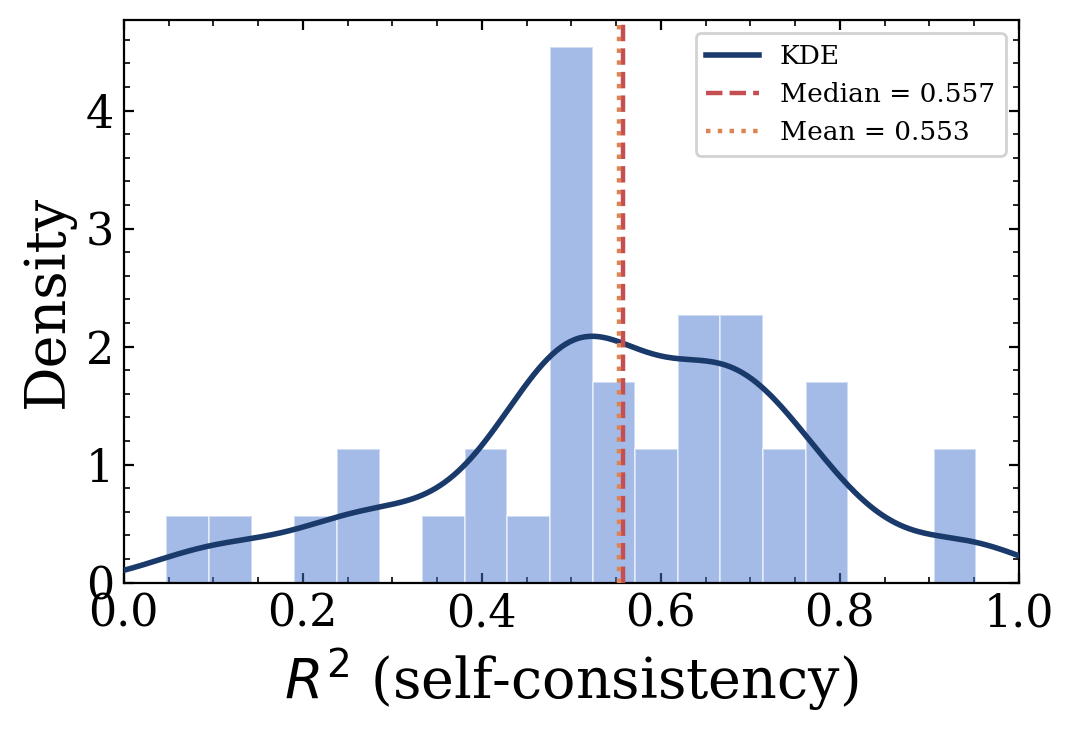}\vspace{-1mm}
    \caption{$R^2$}
    \label{fig:r2_a}
\end{subfigure}
\hfill
\begin{subfigure}{0.32\linewidth}
    \centering
    \includegraphics[width=\linewidth]{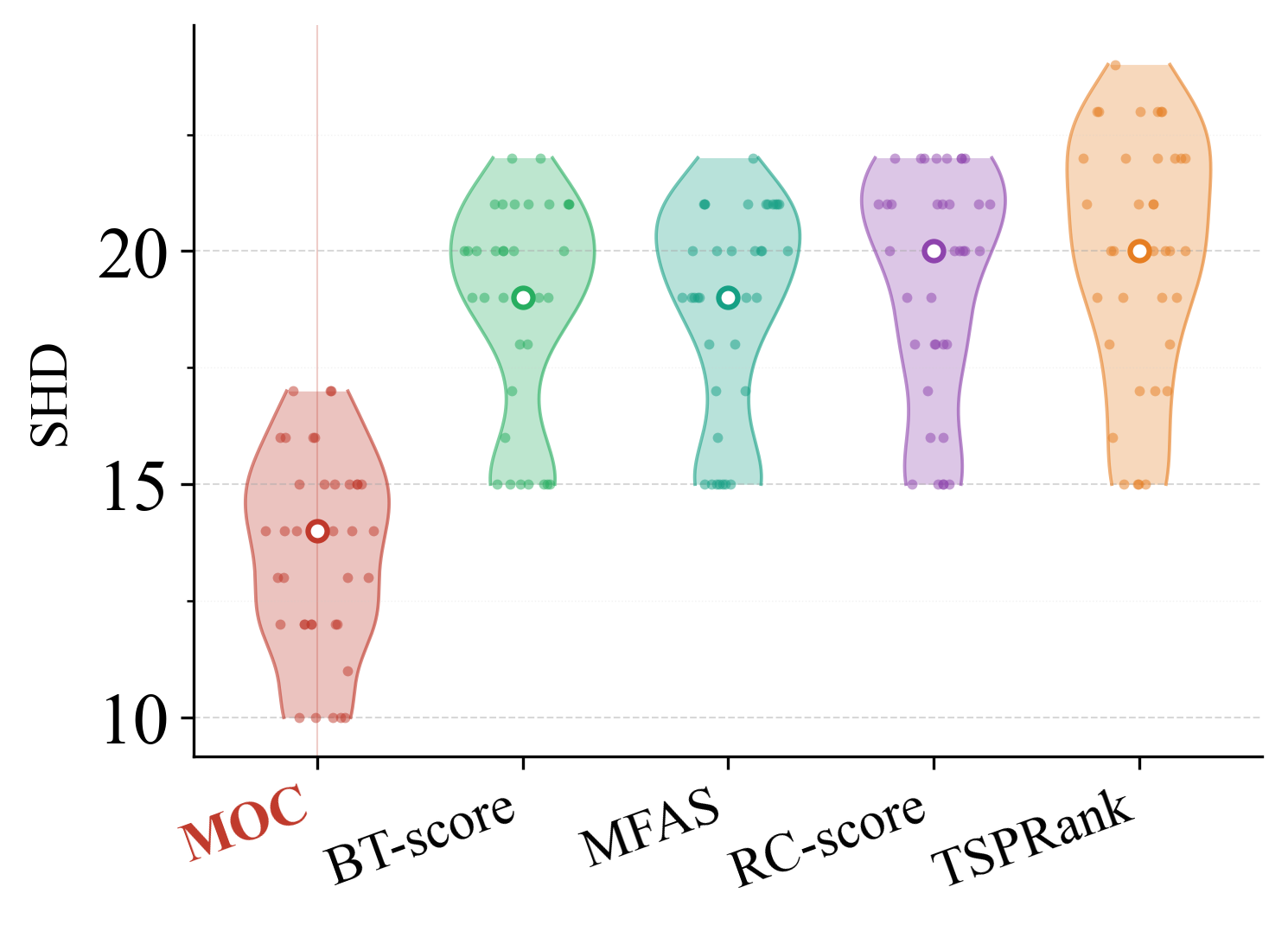}\vspace{-1mm}
    \caption{SHD}
    \label{fig:shd_human}
\end{subfigure}
\hfill
\begin{subfigure}{0.32\linewidth}
    \centering
    \includegraphics[width=\linewidth]{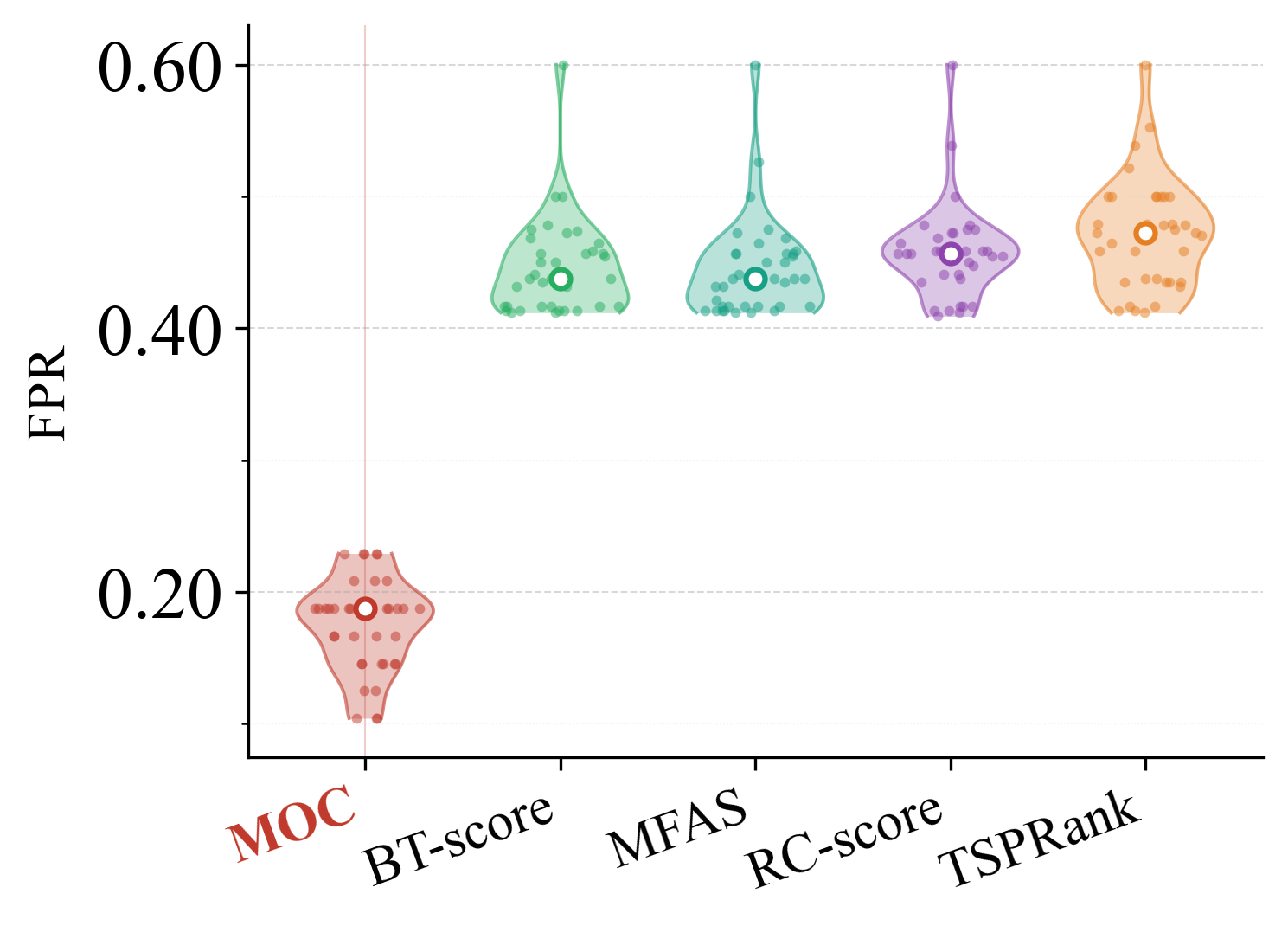}\vspace{-1mm}
    \caption{FPR}
    \label{fig:fpr_human}
\end{subfigure}
\vspace{-2mm}
\caption{Comparison of distributions of three metric on the Asia network in real-world experiments.}
\label{fig:r2_comparison}
\vspace{-6pt}
\end{figure}

As discussed in \citep{kleinberg2025causal}, since individuals maintain distinct causal belief structures, comparing responses against a single prescribed ground truth is likely to be a less meaningful measure of response quality.  
We therefore assess the internal self-consistency of each respondent by examining how well their pairwise judgments can be explained by an overall latent ordering model, quantified via the $R^2$ from fitting such a model to the responses of each individual. As shown in Figure~\ref{fig:r2_a}, $R^2$ values vary substantially across individuals, ranging from low to high levels, with an average of approximately $0.55$. This spread reflects heterogeneity in respondents' internal coherence; nevertheless, most individuals exhibit moderate to high self-consistency, suggesting that most participants provide internally structured judgments reflecting stable individual belief systems.

\subsection{Deviation from Ground-Truth Structure}
To quantify the extent to which human knowledge structures differ from the known ground truth, we next compare the DAG recovered from each respondent against the reference network. Figure~\ref{fig:shd_human} and \ref{fig:fpr_human} present the per-respondent distributions of SHD and FPR across all methods evaluated on human rating data. In both metrics, MOC consistently outperforms the competing baselines by a clear margin. For SHD, the distribution of MOC is clearly concentrated at lower values than those of the baselines, indicating substantially smaller structural deviation from the ground-truth network. At the same time, MOC retains a pronounced advantage in FPR, showing that it is much less likely to introduce spurious edges than competing baselines. These findings are highly consistent with the trends observed in our simulation experiments last section. 

\section{DAG Recovery Given Edge-Separation}

Phase-wise convergence provides a stronger guarantee under structured conditions such as anchor identifiability, residual separation, and IRLS contraction. A complementary but applicable result that requires no requirements on the chain-convergence when aggregated edge evidence is sufficiently structured is discussed. Let $\hat{E}_m$ be the set of directed adjacent pairs decoded from estimated potentials during Phase III. The estimated component-wise edge weight for a directed pair will be 
$\hat{\delta}_m(e):=[\hat{\boldsymbol{\phi}}_m^{\mathrm{(II)}}(u) - \hat{\boldsymbol{\phi}}_m^{\mathrm{(II)}}(v)]_+ \cdot 1[e\in \hat{E}_m]$. Aggregating the component-wise contributions gives the edge score
$\widehat{\Phi}(e):=\widehat{\delta}(e)
=\sum_{m=1}^{M}\widehat{\delta}_m(e)$.
This serves as a confidence score for each directed pair, which is large when components strongly agree on the direction, and small otherwise. Edge-separation asks for a threshold $\tau$ that separates true-edge from non-edge scores with margin $\gamma$ to absorb estimation noise. Crucially, the aggregate evidence need not arise from the true chains.

\begin{definition}\label{def:edgesep}
The components $\{\hat{\boldsymbol{\phi}}_m\}_{m=1}^M$ are \emph{$(\tau,\gamma)$ edge-separating} for $G=(V,E)$ if
there exist $\tau \geq 0, \gamma >0$ and a function $\Phi^{\star}: V\times V \mapsto\mathbb{R}_+$ such that the following conditions hold simultaneously: 
(a) (True-edge coverage) $\Phi^\star(e)\geq\tau+\gamma, \forall e\in E$;
(b) (Non-edge suppression) $\Phi^\star(e)\leq\tau-\gamma, \forall e\notin E$, including reverse edges;
(c) (Estimation accuracy) $\max_{e}|\hat\Phi(e)-\Phi^\star(e)|<\gamma$.
\end{definition}
\begin{theorem}[DAG recovery without true-chain recovery] \label{thm:dag_recovery}
If the recovered components are $(\tau,\gamma)$ edge-separating for the true DAG $G = (V, E)$,
then thresholding the aggregated edge weights at $\tau$ recovers the exact
true edge set: $\hat E_\tau := \{e:\hat\Phi(e)>\tau\} = E$.
Moreover, since $E$ is acyclic, the thresholded graph is already a DAG and any subsequent MWFAS step leaves it unchanged.
\end{theorem}
The brief proof is provided in Appendix \ref{DAG_Recovery} via showing that $E$, $\hat E_{\tau}$ are mutual subsets of each other. 

\section{Conclusion}

In this paper, we proposed Mixture-of-Chains (MOC), a framework for learning causal graph structure from pairwise human judgments. Rather than forcing all judgments into a single global causal ordering or treating them as separate edge-level constraints, MOC represents human knowledge as a mixture of locally coherent causal chains. The central idea is to identify local causal pathways as latent chain components and combine them into a globally consistent DAG. Experiments show that MOC improves both order-level and edge-level recovery over global-ranking baselines. Additional experiments show that MOC-recovered graphs can provide informative structural priors for observational causal discovery in low-sample regimes, suggesting that human knowledge can be an efficient source of prior information. Real-human elicitation experiments provide preliminary evidence that chain-level modeling remains useful when judgments are noisy and heterogeneous. All these results illustrate that human causal judgments contain structural information not captured by isolated edge constraints or a single global ranking. MOC takes a step toward treating human knowledge as structured data for causal discovery and highlights the value of modeling heterogeneous, chain-level reasoning patterns. 

\textbf{Limitation: }Current human studies are limited to relatively small Bayesian networks with a modest number of participants, so larger studies with domain experts and more complex graphs are needed to assess external validity. Scaling elicitation to large and dense systems also remains challenging, since a single annotator may only possess partial knowledge and annotation quality varies. Future work will study adaptive query selection, aggregation across experts, uncertainty-aware decoding, and extensions beyond pairwise judgments to richer forms of causal knowledge.

\begin{ack}
The work of X. Qian was supported in part by the U.S. National Science Foundation~(NSF) grants SHF-2215573, and IIS-2212419. 
\end{ack}

\bibliography{neurips2026/nips}
\bibliographystyle{unsrt}

\newpage
\appendix

\section{Theoretical Analysis}

\subsection{BIC analysis}
\label{subsec:bic_analysis}

In this analysis, we use the Asia network as a representative example.  The chain family is assumed to be known and is given by the ground-truth chain decomposition of the Asia network:
\begin{equation}
\mathcal{C}^{\star}
=
\{C^{\star}_1,\ldots,C^{\star}_K\}.
\end{equation}
The purpose of this analysis is to compare whether human pairwise judgments are
better explained by a single global ordering or by a chain-based representation
defined on the ground-truth chains.

For example, the Asia network contains 28 possible ordered pairs, while the ground-truth chains cover only 18 of them. To make the comparison fair, we compute the BIC of both the global ordering model and the chain-based model only on these 18 chain-covered pairs:
\[
\mathcal D_{\mathcal C^{\star}}
=
\{(z_i,y_i)\in \mathcal D:
(u_i,v_i)\text{ is covered by at least one }C_k^\star\in\mathcal C^\star\}.
\]

The single global ordering model estimates one shared latent potential vector
$\boldsymbol\phi^{\mathrm{glob}}\in\mathbb R^p$:
\begin{equation}
\widehat{\boldsymbol\phi}^{\mathrm{glob}}
=
\arg\min_{\boldsymbol\phi\in\mathbb R^p}
\sum_{(\mathbf z_i,y_i)\in\mathcal D_{\mathcal C^{\star}}}
\left(
y_i-\mathbf z_i^\top \boldsymbol\phi
\right)^2 .
\end{equation}

For each ground-truth chain $C^{\star}_k$, define the corresponding local pair set:
\begin{equation}
\mathcal D_k
=
\left\{
(\mathbf z_i,y_i)\in\mathcal D_{\mathcal C^{\star}}:
(u_i,v_i)\in \mathcal R(C^{\star}_k)
\right\}.
\end{equation}

The chain-specific latent potential vector is fitted by
\begin{equation}
\widehat{\boldsymbol\phi}_k
=
\arg\min_{\boldsymbol\phi_k\in\mathbb R^p}
\sum_{(\mathbf z_i,y_i)\in\mathcal D_k}
\left(
y_i-\mathbf z_i^\top \boldsymbol\phi_k
\right)^2 ,
\qquad k=1,\ldots,K,
\end{equation}
where entries of $\boldsymbol\phi_k$ outside $C^{\star}_k$ are zero-padded.

For each pair $(u_i,v_i)$, define its chain multiplicity as
\begin{equation}
m_i
=
\sum_{k=1}^{K}
\mathbf 1\left\{
(u_i,v_i)\in \mathcal R(C^{\star}_k)
\right\}.
\end{equation}
The overlap-adjusted weight is then
\begin{equation}
\omega_i=\frac{1}{m_i}.
\end{equation}

For a generic potential vector $\boldsymbol\phi$, the weighted residual sum of
squares on chain $C^{\star}_k$ is
\begin{equation}
\mathrm{RSS}^{(w)}_k(\boldsymbol\phi)
=
\sum_{(\mathbf z_i,y_i)\in\mathcal D_k}
\omega_i
\left(
y_i-\mathbf z_i^\top \boldsymbol\phi
\right)^2 .
\end{equation}

The corresponding effective sample size is
\begin{equation}
n^{(w)}_k
=
\sum_{(\mathbf z_i,y_i)\in\mathcal D_k}
\omega_i .
\end{equation}

The weighted BIC contribution of chain $C^{\star}_k$ is
\begin{equation}
\mathrm{BIC}^{(w)}_k(\boldsymbol\phi)
=
n^{(w)}_k
\log
\left(
\frac{\mathrm{RSS}^{(w)}_k(\boldsymbol\phi)}
     {n^{(w)}_k}
\right)
+
d_k\log n^{(w)}_k ,
\end{equation}
where
\begin{equation}
d_k=|C^{\star}_k|-1 .
\end{equation}

The decomposed BIC score for the global ordering model is
\begin{equation}
\mathrm{BIC}^{\mathrm{decomp}}_{\mathrm{glob}}
=
\sum_{k=1}^{K}
\mathrm{BIC}^{(w)}_k
\left(
\widehat{\boldsymbol\phi}^{\mathrm{glob}}
\right).
\end{equation}

The decomposed BIC score for the ground-truth-chain-based MOC representation is
\begin{equation}
\mathrm{BIC}^{\mathrm{decomp}}_{\mathrm{MOC}}
=
\sum_{k=1}^{K}
\mathrm{BIC}^{(w)}_k
\left(
\widehat{\boldsymbol\phi}_k
\right).
\end{equation}
For each expert, the global potential is fitted once on the chain-covered pairs and then evaluated on each ground-truth chain without refitting. The chain-based representation instead fits a separate potential vector for each chain. For reporting, we use the negative BIC scores:
\begin{equation}
S_{\mathrm{glob}}
=
-\mathrm{BIC}^{\mathrm{decomp}}_{\mathrm{glob}},
\qquad
S_{\mathrm{MOC}}
=
-\mathrm{BIC}^{\mathrm{decomp}}_{\mathrm{MOC}}.
\end{equation}
A larger score indicates stronger support after balancing goodness of fit and model complexity.

\subsection{Proof of DAG Recovery}
\label{DAG_Recovery}

\begin{proof}
The proof establishes Theorem \ref{thm:dag_recovery} by showing that the two sets are mutual subsets of each other, namely, $E\subseteq \hat{E}_{\tau}$ and $\hat{E}_{\tau} \subseteq E$. We prove them separately, and then conclude they are equal. Each direction uses condition (c) to connect $\hat{\Phi}$ and $\Phi^{\star}$, and one of the conditions (a) or (b) to connect $\Phi^{\star}$ to the threshold $\tau$. 

We show that $(u,v)\in\hat E_\tau \iff (u,v)\in E$, i.e., that $\hat\Phi(u,v)>\tau$ if and only if $(u,v)\in E$.

\emph{True edges are retained ($E\subseteq\hat E_\tau$):} Let $e=(u,v)\in E$. By Definition~\ref{def:edgesep}(a), $\Phi^\star(e)\ge\tau+\gamma$ and by definition~\ref{def:edgesep}(c), $|\hat\Phi(e)-\Phi^\star(e)|<\gamma$, 
together we have  $\hat\Phi(e)>\Phi^\star(e)-\gamma\ge(\tau+\gamma)-\gamma=\tau$. Therefore $e\in\hat E_\tau$.

\emph{False edges are excluded ($\hat E_\tau\subseteq E$):} 
Similarly, let $e=(u,v)\notin E$ (including the reverse edges of the true edges).
By Definition~\ref{def:edgesep}(b), $\Phi^\star(e)\le\tau-\gamma$.
By Definition~\ref{def:edgesep}(c), $\hat\Phi(e)<\Phi^\star(e)+\gamma\le(\tau-\gamma)+\gamma=\tau$.
Therefore $e\notin\hat E_\tau$.

\emph{Conclusion:} Both inclusions hold simultaneously, so $\hat E_\tau=E^*$.
Since $E$ is a DAG, $\hat E_\tau$ is acyclic; any MWFAS step returns it unchanged.
\end{proof}

\section{Baseline Solvers}
\label{app:baselines}

This section describes the baseline ranking-based solvers used in our experiments. 
All baselines take the same pairwise elicitation input as in Section~\ref{sec:problem_setup}. 
Let \(V=\{1,\ldots,p\}\) denote the set of variables, and let
\[
\mathcal Q=\{(u_i,v_i,y_i)\}_{i=1}^{n_Q}
\]
denote the queried pairs with signed causal-strength scores. 
Following the convention in the main text, \(y_i>0\) indicates that \(u_i\) is judged to be causally upstream of \(v_i\), \(y_i<0\) indicates the reverse direction, and \(y_i=0\) indicates no perceived causal relation. 
Pairs with zero score, or optionally scores below a threshold \(\tau\), are excluded:
\[
\mathcal Q_{\mathrm{thr}}
=
\{(u_i,v_i,y_i)\in\mathcal Q:\ y_i\neq 0,\ |y_i|\ge \tau\}.
\]
After each baseline produces pairwise direction scores, we decode a DAG using the same greedy acyclicity-enforcing procedure: candidate directed edges are sorted in descending order of confidence and added one by one to an initially empty graph, skipping any edge whose addition would create a directed cycle.

\subsection{Rank Centrality}
\label{sec:RC}

We implement the Rank Centrality baseline \citep{negahban2012iterative} by converting signed pairwise causal scores into a Markov chain over variables. 
For each retained comparison \((u_i,v_i,y_i)\in\mathcal Q_{\mathrm{thr}}\), we map the signed score to a preference probability
\[
p_{u_i\succ v_i}
=
\sigma(\beta y_i),
\qquad
\sigma(x)=\frac{1}{1+\exp(-x)},
\]
where \(\beta>0\) is a fixed scaling parameter, and \(p_{v_i\succ u_i}=1-p_{u_i\succ v_i}\).

We construct a transition matrix \(P\in\mathbb R^{p\times p}\) supported on the queried comparison graph. 
For each retained pair \((u_i,v_i,y_i)\), we add
\[
P_{u_i v_i} \mathrel{+}= p_{v_i\succ u_i},
\qquad
P_{v_i u_i} \mathrel{+}= p_{u_i\succ v_i}.
\]
Rows are then normalized to sum to one. 
If a variable has zero outgoing weight, its transition probabilities are set to the uniform distribution over \(V\). 
To guarantee ergodicity, we use teleport regularization:
\[
\widetilde P
=
(1-\alpha)P
+
\alpha \frac{1}{p}\mathbf 1\mathbf 1^\top,
\]
where \(\alpha\in(0,1)\) and \(\mathbf 1\) is the all-ones vector.

The Rank Centrality score vector \(\boldsymbol r^{\mathrm{RC}}\in\Delta^p\) is the stationary distribution of this Markov chain:
\[
(\boldsymbol r^{\mathrm{RC}})^\top
=
(\boldsymbol r^{\mathrm{RC}})^\top \widetilde P,
\qquad
\sum_{u=1}^{p} r^{\mathrm{RC}}_u=1.
\]
For each retained pair, we define
\[
f_{\mathrm{RC}}(u_i,v_i)
=
r^{\mathrm{RC}}_{u_i}
-
r^{\mathrm{RC}}_{v_i},
\qquad
a_{\mathrm{RC}}(u_i,v_i)
=
|f_{\mathrm{RC}}(u_i,v_i)|.
\]
If \(f_{\mathrm{RC}}(u_i,v_i)>0\), we propose \(u_i\to v_i\); otherwise, we propose \(v_i\to u_i\). 
The candidate edges are then greedily decoded into an acyclic graph as described above, yielding \(\widehat E_{\mathrm{RC}}\).

\subsection{Bradley--Terry Model}
\label{sec:BT}

We implement the Bradley--Terry (BT) baseline by fitting one latent utility parameter \(\theta_u\in\mathbb R\) for each variable \(u\in V\). 
For each retained comparison \((u_i,v_i,y_i)\in\mathcal Q_{\mathrm{thr}}\), the model assumes
\[
\mathbb P(u_i\succ v_i)
=
\sigma(\theta_{u_i}-\theta_{v_i}),
\qquad
\sigma(x)=\frac{1}{1+\exp(-x)}.
\]
The observed direction is determined by the sign of \(y_i\). 
The parameters are estimated by maximizing the regularized log-likelihood
\[
\mathcal L_{\mathrm{BT}}(\boldsymbol{\theta})
=
\sum_{(u_i,v_i,y_i)\in\mathcal Q_{\mathrm{thr}}}
\log \sigma\!\left(
\operatorname{sign}(y_i)(\theta_{u_i}-\theta_{v_i})
\right)
-
\frac{\lambda_{\mathrm{BT}}}{2}
\|\boldsymbol{\theta}\|_2^2,
\]
where \(\lambda_{\mathrm{BT}}\ge 0\) is an \(\ell_2\) regularization parameter. 
To remove translation invariance, we center the solution so that
\[
\sum_{u=1}^{p}\theta_u=0.
\]

After optimization, we define the BT pairwise score and confidence as
\[
f_{\mathrm{BT}}(u_i,v_i)
=
\theta_{u_i}-\theta_{v_i},
\qquad
a_{\mathrm{BT}}(u_i,v_i)
=
|f_{\mathrm{BT}}(u_i,v_i)|.
\]
The sign of \(f_{\mathrm{BT}}(u_i,v_i)\) determines the candidate direction, and the confidence \(a_{\mathrm{BT}}(u_i,v_i)\) determines the greedy decoding order. 
The resulting edge set is denoted by \(\widehat E_{\mathrm{BT}}\).

\subsection{Score-Calibrated Bradley--Terry Model}
\label{sec:softBT}

We also implement a score-calibrated Bradley--Terry variant that uses the magnitude of the elicited score rather than only its sign. 
Each retained score is first mapped to a soft preference target
\[
p_{u_i\succ v_i}
=
\sigma(\beta y_i),
\]
where \(\beta>0\) controls the calibration scale. 
The BT model predicts
\[
\widehat p_{u_i\succ v_i}
=
\sigma(\theta_{u_i}-\theta_{v_i}).
\]
The parameters \(\boldsymbol{\theta}=(\theta_1,\ldots,\theta_p)\) are estimated by minimizing the regularized cross-entropy loss
\[
\mathcal L_{\mathrm{softBT}}(\boldsymbol{\theta})
=
-
\sum_{(u_i,v_i,y_i)\in\mathcal Q_{\mathrm{thr}}}
\left[
p_{u_i\succ v_i}\log \widehat p_{u_i\succ v_i}
+
(1-p_{u_i\succ v_i})
\log\bigl(1-\widehat p_{u_i\succ v_i}\bigr)
\right]
+
\frac{\lambda_{\mathrm{BT}}}{2}
\|\boldsymbol{\theta}\|_2^2.
\]
As in the standard BT model, we impose the centering constraint
\[
\sum_{u=1}^{p}\theta_u=0.
\]

After optimization, the score-calibrated BT pairwise score and confidence are
\[
f_{\mathrm{softBT}}(u_i,v_i)
=
\theta_{u_i}-\theta_{v_i},
\qquad
a_{\mathrm{softBT}}(u_i,v_i)
=
|f_{\mathrm{softBT}}(u_i,v_i)|.
\]
Candidate directions are determined by the sign of \(f_{\mathrm{softBT}}\), and the final acyclic edge set obtained by greedy decoding is denoted by \(\widehat E_{\mathrm{softBT}}\).

\section{Observational Experiment Setup}
\label{sec:obs_experiment}

This section describes the observational-data experiments used to evaluate whether the proposed human-knowledge prior can improve standard causal discovery methods. We consider both purely observational learning and prior-augmented learning, where the prior DAG is derived from \textbf{MOC} and \textbf{generated randomly}.

\paragraph{Data generation}

We generate continuous observational data from a linear Gaussian structural equation model defined on a ground-truth DAG $\mathcal{G}=(V,E)$. Let $A$ denote the adjacency matrix of $\mathcal{G}$. For each directed edge $i\rightarrow j\in E$, the corresponding structural coefficient is sampled once as
\[
W_{ij}=s_{ij}a_{ij},
\]
where $s_{ij}\in\{-1,+1\}$ is sampled uniformly at random and
$a_{ij}\sim \mathrm{Uniform}(0.5,2.0)$. Each node has a node-specific exogenous noise level
\[
\sigma_j \sim \mathrm{Uniform}(0.5,1.5).
\]
Samples are then generated in topological order according to
\[
X_j
=
\sum_{i\in \mathrm{Pa}(j)} W_{ij}X_i+\varepsilon_j,
\qquad
\varepsilon_j\sim \mathcal{N}(0,\sigma_j^2),
\]
where the noise variables are mutually independent. This construction yields a multivariate Gaussian observational distribution whose conditional structure is consistent with the ground-truth DAG.

For each benchmark network, we first generate a pool of $5000$ samples. We then repeatedly subsample datasets of size
$N\in\{50\}$ from this pool. Each sample size is repeated over $30$ independent subsampling trials.

\paragraph{Methods and evaluation settings}

We evaluate five widely used causal discovery methods: NOTEARS~\citep{zheng2018dags}, CAM-UV~\citep{maeda2021causal}, GES~\citep{chickering2002optimal}, HC~\citep{koller2009probabilistic}, and DAG-GNN~\citep{yu2019dag}. Experiments are conducted on three benchmark graphs: Asia, Alzheimer, Insurance.

For each method, we compare three settings:
\texttt{Obs-only}, \texttt{+Ours}, and \texttt{+Random}. The \texttt{Obs-only} setting uses only observational samples. The \texttt{+Ours} setting augments the method with the human-knowledge prior recovered by our approach. The \texttt{+Random} setting uses a randomly generated prior with the same prior budget, serving as a control for whether improvements come from meaningful human knowledge rather than simply from adding additional constraints.

\subsection{Prior Incorporation for Score-Based Methods}

Among the evaluated methods, GES and HC naturally support the incorporation of prior knowledge through their search scores. We therefore incorporate human knowledge into these methods as a soft prior rather than as a hard constraint.

Both GES and HC use a decomposable linear-Gaussian BIC score~\citep{heckerman1995learning,chickering2002optimal,koller2009probabilistic}. 
For a candidate graph $G$, the local score of node $X_j$ with parent set $\mathrm{Pa}_G(j)$ is
\[
s_{\mathrm{LG\mbox{-}BIC}}(X_j,\mathrm{Pa}_G(j))
=
-\frac{n}{2}\log \hat{\sigma}_j^2
-\frac{|\mathrm{Pa}_G(j)|+2}{2}\log n,
\]
where $\hat{\sigma}_j^2$ is the residual variance estimated by ordinary least squares. We omit additive constants independent of $\mathrm{Pa}_G(j)$ because they do not affect score comparisons.

To incorporate prior knowledge, we follow the standard score-based view that background knowledge can be represented as an additive prior term in the structure score~\citep{cooper1992bayesian, claassen2012bayesian, mukherjee2008network}. Specifically, we add an edge-level prior term to the local score:
\[
s_{\mathrm{soft}}(X_j,\mathrm{Pa}_G(j))
=
s_{\mathrm{LG\mbox{-}BIC}}(X_j,\mathrm{Pa}_G(j))
+
\sum_{i\in \mathrm{Pa}_G(j)} \phi_K(i,j),
\]
where
\[
\phi_K(i,j)=
\begin{cases}
w\log(p_{\mathrm{prior}}/p_{\mathrm{base}}),
& (i,j)\in E_K,\\[1mm]
w\log((1-p_{\mathrm{prior}})/p_{\mathrm{base}}),
& (j,i)\in E_K,\\[1mm]
0,
& \text{otherwise}.
\end{cases}
\]
Here, $E_K$ denotes the directed edge set suggested by the prior. In our experiments, we use
$p_{\mathrm{prior}}=0.9$, $p_{\mathrm{base}}=0.5$, and $w=1.0$ by default.

This scoring rule rewards edges that agree with the prior and penalizes edges that contradict it. Importantly, the prior does not deterministically force an edge to appear or disappear. Instead, it biases the search procedure while still allowing sufficiently strong observational evidence to override the prior.

\subsection{Prior Incorporation for Non-Score-Based Methods}

The remaining methods, NOTEARS, CAM-UV, and DAG-GNN, do not provide a direct mechanism for adding the same edge-level soft prior to their optimization objectives. To keep the comparison consistent across methods, we therefore incorporate prior knowledge through a post-estimation projection step.

Each method is first run using observational data only. The resulting graph estimate is then projected onto the prior constraints as follows. Edges blacklisted by the prior are removed. For every whitelisted edge, its reverse direction is removed if present, and the whitelisted direction is added. This produces a prior-consistent graph while preserving the observational estimate whenever it does not conflict with the prior.

For NOTEARS, the learned weighted adjacency matrix is first thresholded at $0.3$ to obtain a binary graph estimate before applying this projection. CAM-UV and DAG-GNN are processed analogously: the method first produces an observational graph estimate, and the human prior is imposed only in the final projection step.

\subsection{Two Alternative Generation Mechanisms}
\label{sub:alt_method}

To assess sensitivity to the chain-based rating generator, we consider two alternative mechanisms on the Asia network.
Both mechanisms use the ratings of 37 human participants to estimate the full covariance matrix $\widehat{\Sigma}$ of the 28 pairwise scores. We independently generate 30 synthetic experts under each mechanism.

\paragraph{Human-calibrated generation.}
We estimate the mean rating vector $\widehat{\mu}$ from the same human participants and sample each synthetic expert's raw ratings from $\mathcal{N}(\widehat{\mu},\widehat{\Sigma})$. This mechanism captures the empirical average judgments, pair-specific variability, and correlations between different pairwise ratings, without explicitly constructing latent chains or imposing a global ordering.

\paragraph{Single-global-order generation.}
For each synthetic expert, we independently draw eight node potentials from $\operatorname{Uniform}(-10,10)$ and assign them in descending order along a fixed topological ordering of the reference Asia DAG. We then generate raw ratings from $\mathcal{N}(Z\phi,\widehat{\Sigma})$, where $Z\phi$ contains the pairwise potential differences. Thus, experts share one underlying global order but differ in their potential gaps and correlated rating noise. The reference ordering is used only for data generation and is not provided to the evaluated methods. Unlike the main generator, this mechanism uses a single global potential vector rather than aggregating chain-specific ratings.

\paragraph{Rescaling and evaluation.}
For both mechanisms, we rescale each expert's raw rating vector by dividing by its maximum absolute entry and multiplying by 10. This places all scores in $[-10,10]$ without clipping or rounding, while preserving their signs and relative magnitudes within each expert. The Gaussian models above describe the ratings before this rescaling. MOC and the baselines receive the same generated ratings and estimate one DAG per expert. MOC uses a fixed hyperparameter configuration across both
mechanisms, without retuning on the synthetic experts. We report mean performance and standard errors across the 30 experts for each mechanism.

\section{Additional Experimental Results}
\label{sec:add_exper}

\subsection{Additional Results On Synthetic Data Setting}
\label{sub:add_exp}

In continuation of the results presented in Section~\ref{sec:experiments} of the main paper, we provide additional experimental results for synthetic data on Bayesian networks with different scales. We report extended simulation results corresponding to Section~\ref{subsec:single-expert-results}. These results further examine whether the proposed MOC method improves causal ordering and graph recovery under certain pairwise-rating settings.

\begin{table*}[!t]
\centering
\caption{Results on the Asia network under two alternative rating-generation mechanisms. Values are mean $\pm$ SE across
30 synthetic experts. \textbf{Bold} indicates the best mean
among the five methods.}
\label{tab:alternative_mechanisms}
\small
\setlength{\tabcolsep}{6pt}
\renewcommand{\arraystretch}{1.1}
\begin{tabular}{lcccc}
\toprule
\multirow{2}{*}{Method}
& \multicolumn{2}{c}{Human-calibrated generation}
& \multicolumn{2}{c}{Global-order generation} \\
\cmidrule(lr){2-3}\cmidrule(lr){4-5}
& SHD $\downarrow$ & FPR $\downarrow$
& SHD $\downarrow$ & FPR $\downarrow$ \\
\midrule
MoC
& $\mathbf{14.100 \pm 0.319}$
& $\mathbf{0.202 \pm 0.006}$
& $\mathbf{11.800 \pm 0.485}$
& $\mathbf{0.167 \pm 0.007}$ \\
RC-Score
& $21.967 \pm 0.195$
& $0.458 \pm 0.004$
& $20.633 \pm 0.140$
& $0.430 \pm 0.003$ \\
BT-Score
& $21.600 \pm 0.195$
& $0.450 \pm 0.004$
& $21.267 \pm 0.197$
& $0.443 \pm 0.004$ \\
TSPRank
& $22.533 \pm 0.234$
& $0.469 \pm 0.005$
& $23.100 \pm 0.154$
& $0.481 \pm 0.003$ \\
MFAS
& $21.833 \pm 0.220$
& $0.455 \pm 0.005$
& $21.200 \pm 0.200$
& $0.442 \pm 0.004$ \\
\bottomrule
\end{tabular}
\end{table*}

\clearpage
\subsection{Component Recovery Diagnostics}
\label{app:component-recovery}

\begin{figure}[htbp]
    \centering
    \includegraphics[width=\linewidth]{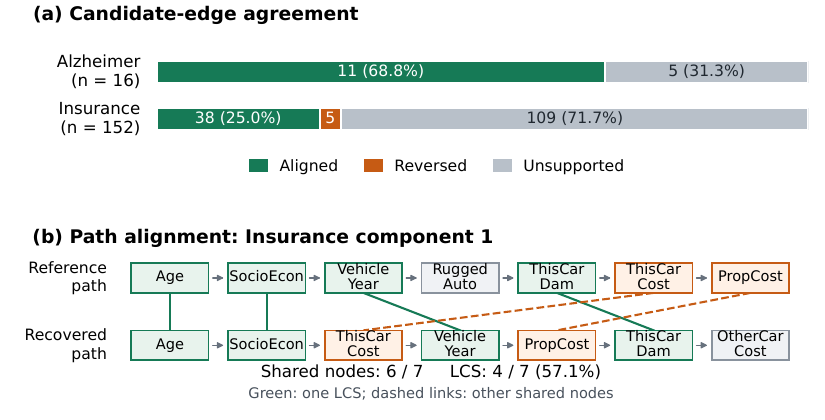}
    \caption{Component diagnostics after Phase II in a noise-free run. (a) Candidate edges pooled across components: green denotes a matching reference directed edge, orange a reversed reference edge, and gray an unsupported direct adjacency. (b) Insurance component~$1$ and its best-LCS reference path share six of seven nodes, but only four form an order-preserving subsequence. Green highlights one LCS, dashed orange links connect other shared nodes, and gray nodes occur in only one of the two paths.}
    \label{fig:component-diagnostic}
\end{figure}

\begin{figure}[p]
    \centering
    \includegraphics[width=\linewidth,height=0.72\textheight,keepaspectratio]{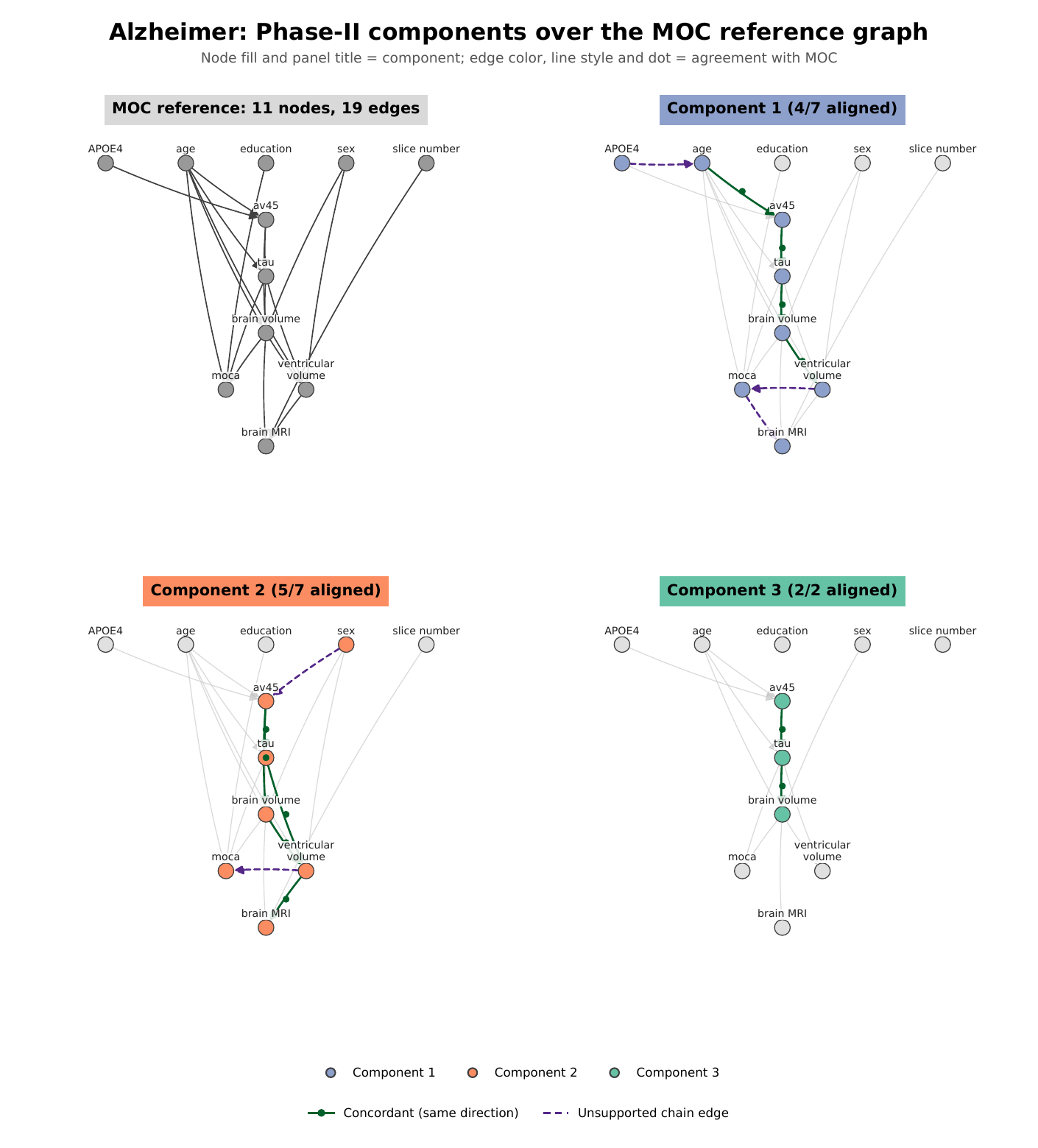}
    \caption{Ground-truth DAG (first panel) and three Phase-II components on Alzheimer (11 nodes, 19 edges). Across components, 11 of 16 candidate edges match the reference directed edges.}
    \label{fig:components-alzheimer}
\end{figure}

\begin{figure}[p]
    \centering
    \includegraphics[width=\linewidth,height=0.87\textheight,keepaspectratio]{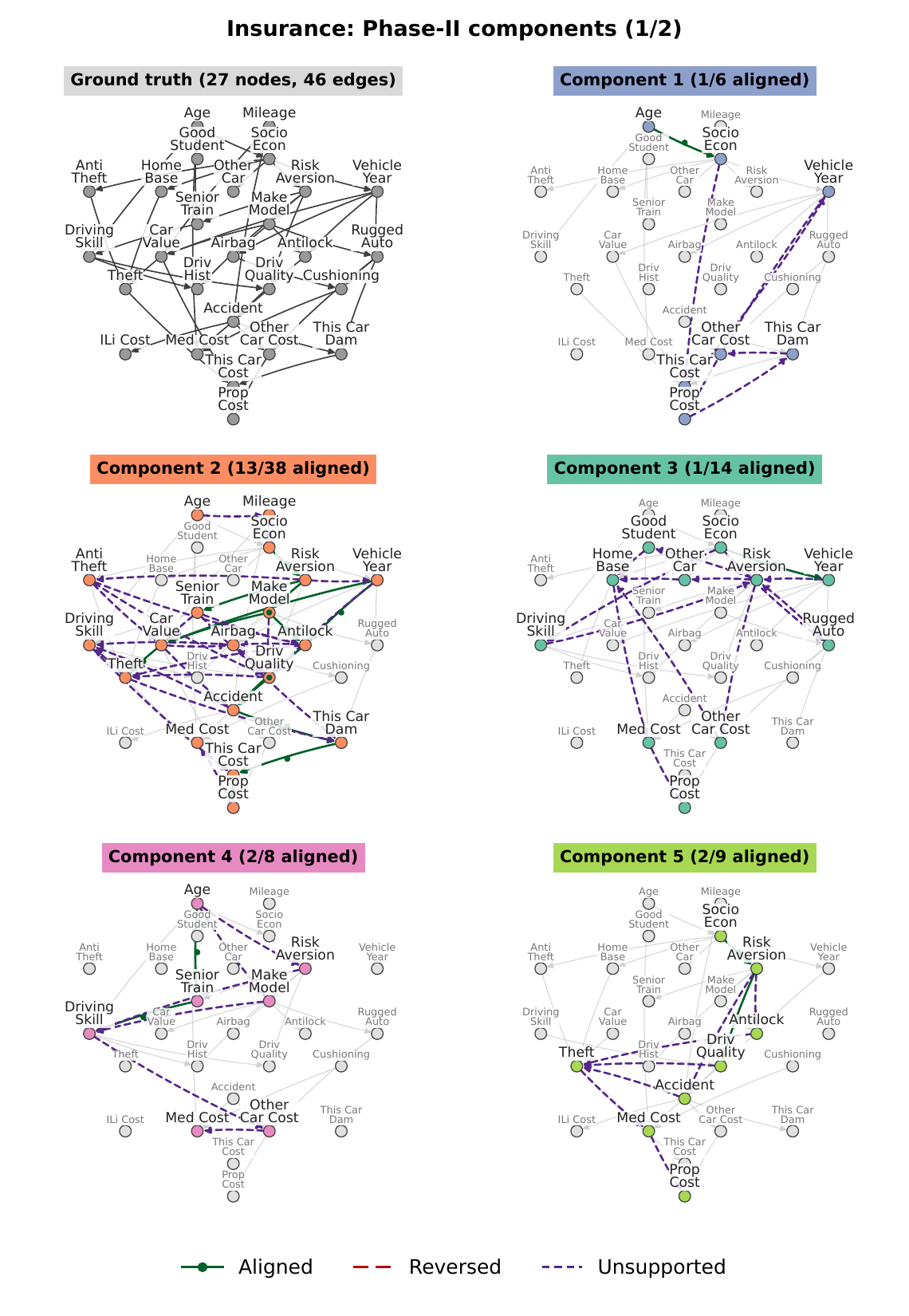}
    \caption{Ground-truth DAG (first panel) and Phase-II components 1--5 on Insurance (27 nodes, 46 reference edges).}
    \label{fig:components-insurance}
\end{figure}

We provide detailed diagnostics for the refined Phase-II components analyzed in Section~\ref{subsec:component-analysis}, using one noise-free synthetic run. The reference DAGs are identical to those used in the MOC evaluation: $11$ nodes and $19$ edges for Alzheimer, and $27$ nodes and $46$ edges for Insurance. Candidate edges connect neighboring score levels, with ties inducing alternative connections. Counts are pooled across components before graph aggregation. Figure~\ref{fig:component-diagnostic} summarizes edge/path agreement; Figures~\ref{fig:components-alzheimer} and~\ref{fig:components-insurance} visualize the components in a shared reference-graph layout for each network.

At the edge level, $11$ of $16$ candidate edges on Alzheimer match reference directed edges ($68.8\%$). On Insurance, $38$ of $152$ candidates match ($25.0\%$), while $5$ reverse a reference edge and $109$ have no direct adjacency in the reference graph. Unsupported adjacencies therefore account for $109$ of the $114$ errors ($95.6\%$), identifying direct-adjacency recovery as the dominant source of error in this diagnostic.

At the path level, we match candidate paths to true root-to-leaf paths using the longest common subsequence (LCS), which preserves causal order, and node overlap, which ignores order. Best-path LCS coverage is normalized by the candidate path length and reaches $75\%$, $80\%$, and $100\%$ for the three Alzheimer components; four of the eleven Insurance components reach at least $80\%$. These best matches are selected over the alternatives induced by ties, so high coverage establishes agreement for a candidate path without validating every node in its component. Node overlap can also conceal ordering errors: Insurance component~$1$ shares six of its seven nodes with its best-LCS reference path, but only four form an order-preserving subsequence ($57.1\%$ coverage; Figure~\ref{fig:component-diagnostic}b).

Path agreement permits shortcuts over intermediate variables. For example, a candidate path in Insurance component~$6$ achieves $100\%$ LCS coverage, yet its adjacency from \texttt{RiskAversion} to \texttt{DrivingSkill} skips \texttt{SeniorTrain} on the reference path; only five of the component's seven candidate edges are correct direct edges. These observations suggest that component mixing, ordering errors, and skipped intermediate variables limit direct-edge recovery despite meaningful partial orderings. Such errors can propagate when recovered edges are enforced as structural priors, and enforcing acyclicity does not guarantee correct adjacencies. Improving component purity, separating branches, and calibrating the conversion of local orderings into direct-edge priors are therefore directions for further work.

\begin{figure}[p]
    \centering
    \includegraphics[width=\linewidth,height=0.87\textheight,keepaspectratio]{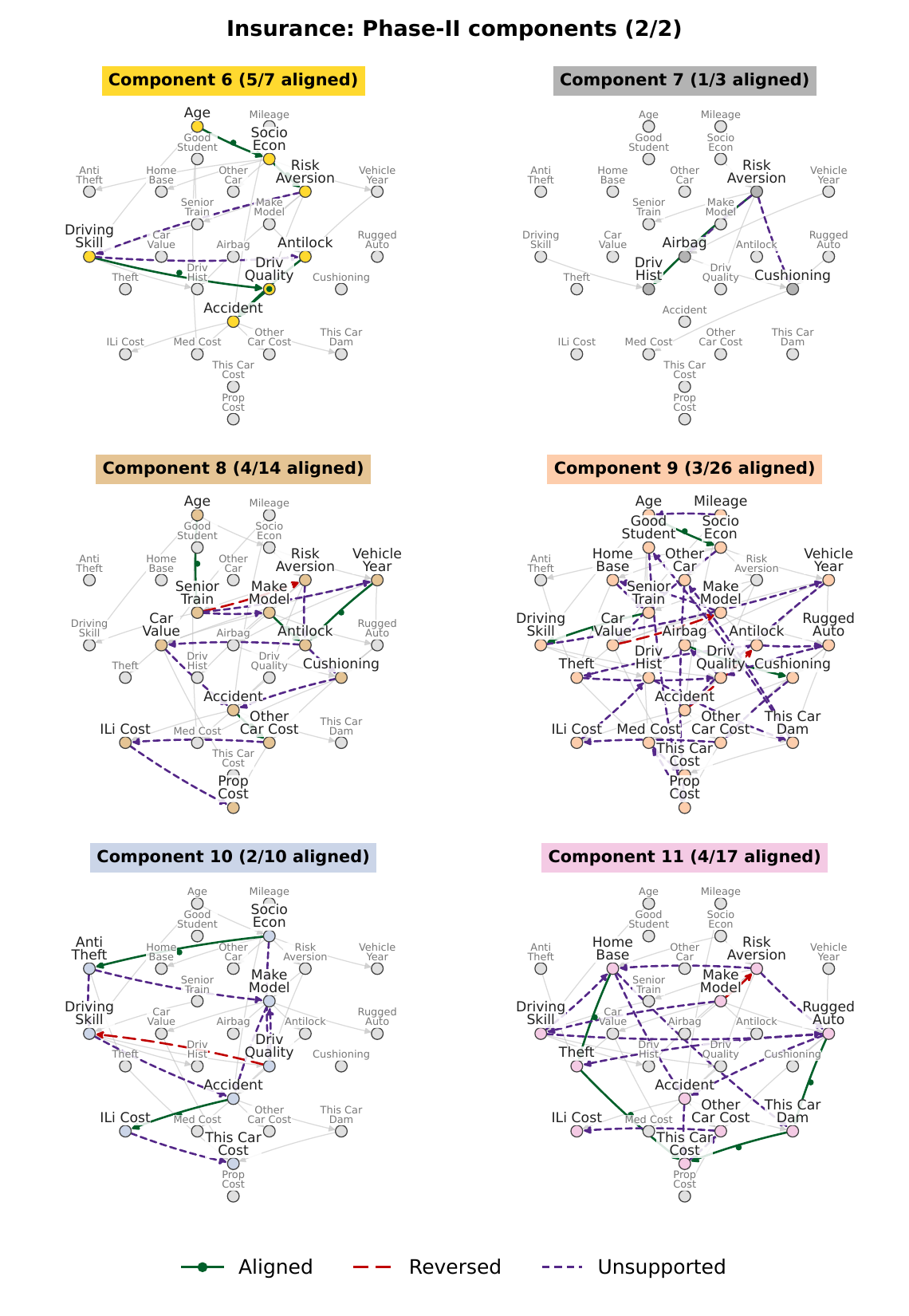}
    \caption{Phase-II components 6--11 on Insurance. Across all eleven components, 38 of 152 candidate edges are aligned, 5 reversed, and 109 unsupported.}
    \label{fig:components-insurance-continued}
\end{figure}

\clearpage

\subsection{Additional Results On Observational Data Setting}

As discussed in Section~\ref{subsec:obs_exper}, we provide additional results in Table~\ref{tab:cont_metrics} for the observational-data experiments. In this setting, we evaluate whether the graph recovered by MOC can serve as efficient prior knowledge for standard observational causal discovery algorithms.

\begin{table*}[htbp]
\centering
\caption{Continuous-data causal discovery with observational data
(Obs), MOC priors (+Ours), and matched random priors (+Rand).
\textbf{Bold} indicates the best
mean across the three settings for each algorithm and metric,
determined before rounding.}
\label{tab:cont_metrics}

\fontsize{7pt}{8pt}\selectfont
\setlength{\tabcolsep}{2.2pt}
\renewcommand{\arraystretch}{0.95}

\begin{adjustbox}{max width=\textwidth}
\begin{tabular}{ll ccc ccc ccc ccc}
\toprule
\multirow{2}{*}{\textbf{Dataset}}
& \multirow{2}{*}{\textbf{Algorithm}}
& \multicolumn{3}{c}{\textbf{Dtop $\downarrow$}}
& \multicolumn{3}{c}{\textbf{SHD $\downarrow$}}
& \multicolumn{3}{c}{\textbf{Recall $\uparrow$}}
& \multicolumn{3}{c}{\textbf{FPR $\downarrow$}} \\
\cmidrule(lr){3-5}
\cmidrule(lr){6-8}
\cmidrule(lr){9-11}
\cmidrule(lr){12-14}
& & Obs & +Ours & +Rand
& Obs & +Ours & +Rand
& Obs & +Ours & +Rand
& Obs & +Ours & +Rand \\
\midrule

% =============== Asia ===============
\multirow{5}{*}{\textbf{Asia}}
& NOTEARS
& 5.73 & \textbf{2.53} & 3.97
& 12.27 & \textbf{6.73} & 16.33
& 0.25 & \textbf{0.81} & 0.36
& 0.13 & \textbf{0.11} & 0.23 \\
& CAM-UV
& 4.40 & \textbf{1.93} & 4.13
& 10.87 & \textbf{7.90} & 15.63
& 0.18 & \textbf{0.70} & 0.29
& \textbf{0.09} & 0.11 & 0.21 \\
& GES
& 2.97 & \textbf{1.03} & 3.23
& 8.30 & \textbf{3.93} & 9.20
& 0.55 & \textbf{0.83} & 0.51
& 0.10 & \textbf{0.05} & 0.11 \\
& HC
& 3.30 & \textbf{1.17} & 3.37
& 8.80 & \textbf{4.20} & 9.63
& 0.53 & \textbf{0.81} & 0.49
& 0.10 & \textbf{0.06} & 0.12 \\
& DAG-GNN
& 4.70 & \textbf{2.77} & 3.77
& 14.23 & \textbf{8.93} & 17.87
& 0.28 & \textbf{0.78} & 0.35
& 0.18 & \textbf{0.15} & 0.26 \\
\midrule

% =============== Alzheimer ===============
\multirow{5}{*}{\textbf{Alzheimer}}
& NOTEARS
& 12.97 & \textbf{4.37} & 9.63
& 27.87 & \textbf{15.20} & 37.87
& 0.22 & \textbf{0.75} & 0.26
& \textbf{0.05} & \textbf{0.05} & 0.11 \\
& CAM-UV
& 8.83 & \textbf{2.43} & 9.00
& 28.37 & \textbf{14.03} & 38.20
& 0.15 & \textbf{0.75} & 0.20
& \textbf{0.04} & \textbf{0.04} & 0.10 \\
& GES
& 8.77 & \textbf{3.87} & 8.70
& 30.63 & \textbf{16.33} & 31.83
& 0.48 & \textbf{0.76} & 0.48
& 0.10 & \textbf{0.06} & 0.10 \\
& HC
& 8.80 & \textbf{3.90} & 8.97
& 33.03 & \textbf{16.53} & 33.23
& 0.47 & \textbf{0.77} & 0.47
& 0.11 & \textbf{0.06} & 0.11 \\
& DAG-GNN
& 16.43 & \textbf{6.03} & 11.87
& 53.63 & \textbf{30.60} & 58.60
& 0.13 & \textbf{0.72} & 0.16
& 0.18 & \textbf{0.13} & 0.21 \\
\midrule

% =============== Insurance ===============
\multirow{5}{*}{\textbf{Insurance}}
& NOTEARS
& 30.47 & \textbf{21.13} & 29.03
& \textbf{62.27} & 79.57 & 84.43
& 0.22 & \textbf{0.47} & 0.24
& \textbf{0.03} & 0.08 & 0.07 \\
& CAM-UV
& 25.87 & \textbf{20.57} & 26.57
& \textbf{69.40} & 86.63 & 91.10
& 0.11 & \textbf{0.38} & 0.15
& \textbf{0.04} & 0.08 & 0.07 \\
& GES
& \textbf{22.03} & 22.37 & 22.07
& 84.70 & \textbf{83.33} & 84.70
& 0.41 & \textbf{0.42} & 0.41
& \textbf{0.08} & \textbf{0.08} & \textbf{0.08} \\
& HC
& 21.60 & \textbf{21.40} & 21.53
& 86.30 & \textbf{84.83} & 87.67
& 0.42 & \textbf{0.44} & 0.41
& \textbf{0.09} & \textbf{0.09} & \textbf{0.09} \\
& DAG-GNN
& 29.27 & \textbf{23.40} & 29.43
& \textbf{77.50} & 94.90 & 100.27
& 0.15 & \textbf{0.40} & 0.18
& \textbf{0.05} & 0.10 & 0.09 \\
\midrule

% =============== Road Safety ===============
\multirow{5}{*}{\textbf{Road Safety}}
& NOTEARS
& 6.17 & \textbf{4.83} & 5.73
& 16.47 & \textbf{15.77} & 22.17
& 0.26 & \textbf{0.56} & 0.32
& \textbf{0.11} & 0.14 & 0.19 \\
& CAM-UV
& 3.97 & \textbf{2.53} & 4.13
& 12.67 & \textbf{12.37} & 19.33
& 0.23 & \textbf{0.55} & 0.32
& \textbf{0.05} & 0.09 & 0.15 \\
& GES
& 3.40 & \textbf{1.87} & 3.30
& 11.50 & 11.37 & \textbf{11.13}
& 0.59 & 0.60 & \textbf{0.61}
& 0.09 & 0.09 & \textbf{0.09} \\
& HC
& 4.60 & \textbf{1.83} & 4.43
& 15.37 & \textbf{11.13} & 15.23
& 0.44 & \textbf{0.61} & 0.44
& 0.12 & \textbf{0.09} & 0.12 \\
& DAG-GNN
& 6.93 & 6.53 & \textbf{5.93}
& 21.17 & \textbf{20.73} & 26.73
& 0.12 & \textbf{0.47} & 0.25
& \textbf{0.15} & 0.19 & 0.23 \\
\midrule

% =============== Hip Fracture ===============
\multirow{5}{*}{\textbf{Hip Fracture}}
& NOTEARS
& 5.97 & \textbf{3.03} & 7.83
& \textbf{15.53} & 15.93 & 28.77
& 0.43 & \textbf{0.77} & 0.42
& \textbf{0.02} & 0.06 & 0.09 \\
& CAM-UV
& 10.13 & \textbf{6.00} & 8.70
& 24.63 & \textbf{22.23} & 36.47
& 0.15 & \textbf{0.61} & 0.19
& \textbf{0.05} & 0.08 & 0.11 \\
& GES
& 10.70 & \textbf{8.20} & 10.87
& 30.10 & \textbf{25.60} & 30.63
& 0.35 & \textbf{0.49} & 0.34
& 0.09 & \textbf{0.08} & 0.10 \\
& HC
& 10.80 & \textbf{8.30} & 10.73
& 31.00 & \textbf{25.93} & 31.07
& 0.34 & \textbf{0.48} & 0.34
& 0.10 & \textbf{0.08} & 0.10 \\
& DAG-GNN
& 6.73 & \textbf{4.70} & 7.40
& 27.73 & \textbf{24.33} & 37.73
& 0.44 & \textbf{0.74} & 0.42
& \textbf{0.09} & 0.10 & 0.14 \\
\midrule

% =============== COVID ===============
\multirow{5}{*}{\textbf{COVID}}
& NOTEARS
& 8.17 & \textbf{5.97} & 9.57
& 26.43 & \textbf{11.23} & 37.10
& 0.28 & \textbf{0.89} & 0.31
& \textbf{0.05} & \textbf{0.05} & 0.11 \\
& CAM-UV
& 8.90 & \textbf{4.83} & 9.43
& 29.23 & \textbf{12.07} & 40.13
& 0.14 & \textbf{0.86} & 0.19
& \textbf{0.04} & 0.05 & 0.11 \\
& GES
& 10.07 & \textbf{6.77} & 10.03
& 33.13 & \textbf{23.33} & 33.17
& 0.37 & \textbf{0.57} & 0.37
& 0.09 & \textbf{0.07} & 0.09 \\
& HC
& 10.53 & \textbf{7.30} & 10.30
& 36.23 & \textbf{26.20} & 35.83
& 0.32 & \textbf{0.53} & 0.33
& 0.10 & \textbf{0.08} & 0.10 \\
& DAG-GNN
& 10.53 & \textbf{6.30} & 10.63
& 37.43 & \textbf{17.03} & 47.20
& 0.16 & \textbf{0.89} & 0.26
& 0.09 & \textbf{0.08} & 0.16 \\

\bottomrule
\end{tabular}
\end{adjustbox}
\end{table*}

\subsection{Additional Results On Real Human Setting}

\begin{figure}[!h]
\centering

\begin{subfigure}{0.32\linewidth}
    \centering
    \includegraphics[width=\linewidth]{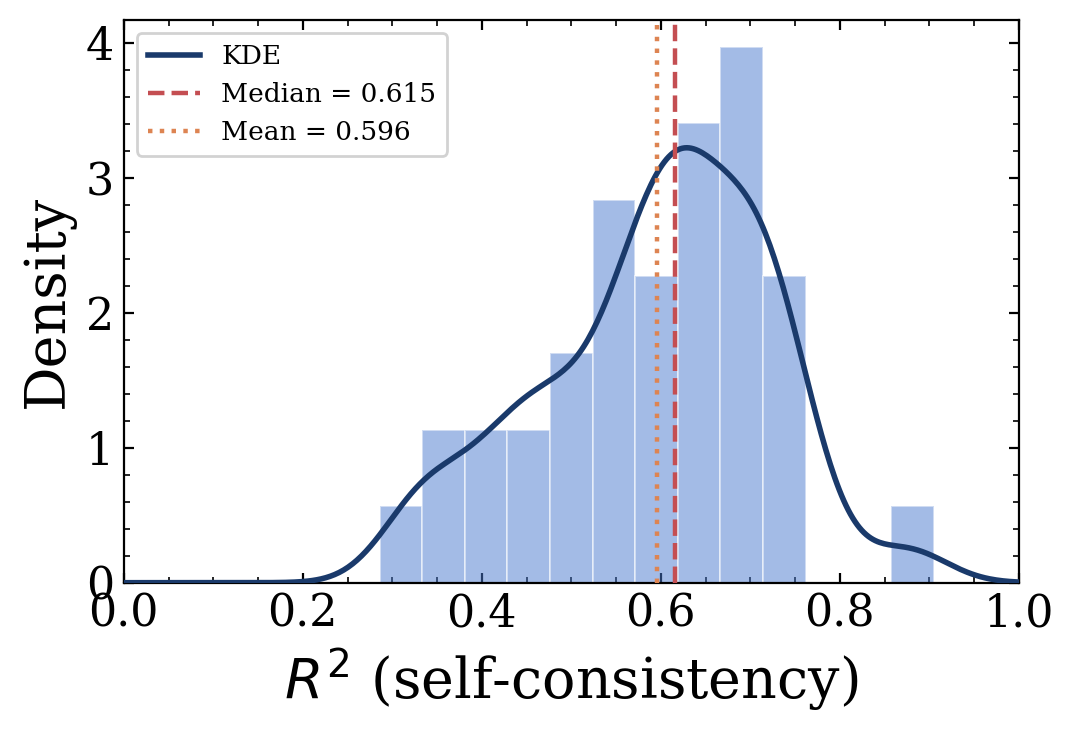}
    \caption{}
\end{subfigure}
\hfill
\begin{subfigure}{0.32\linewidth}
    \centering
    \includegraphics[width=\linewidth]{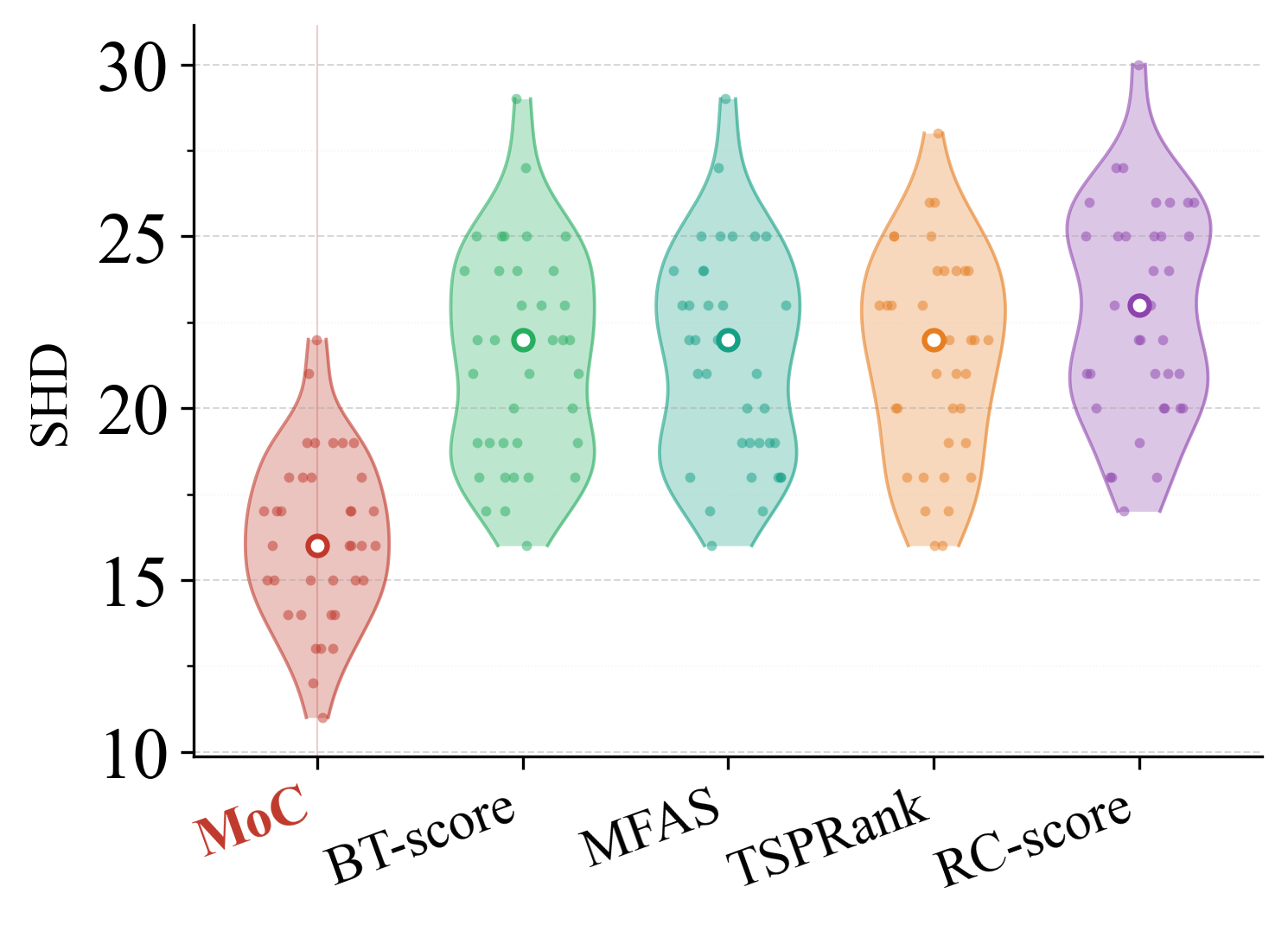}
    \caption{}
\end{subfigure}
\hfill
\begin{subfigure}{0.32\linewidth}
    \centering
    \includegraphics[width=\linewidth]{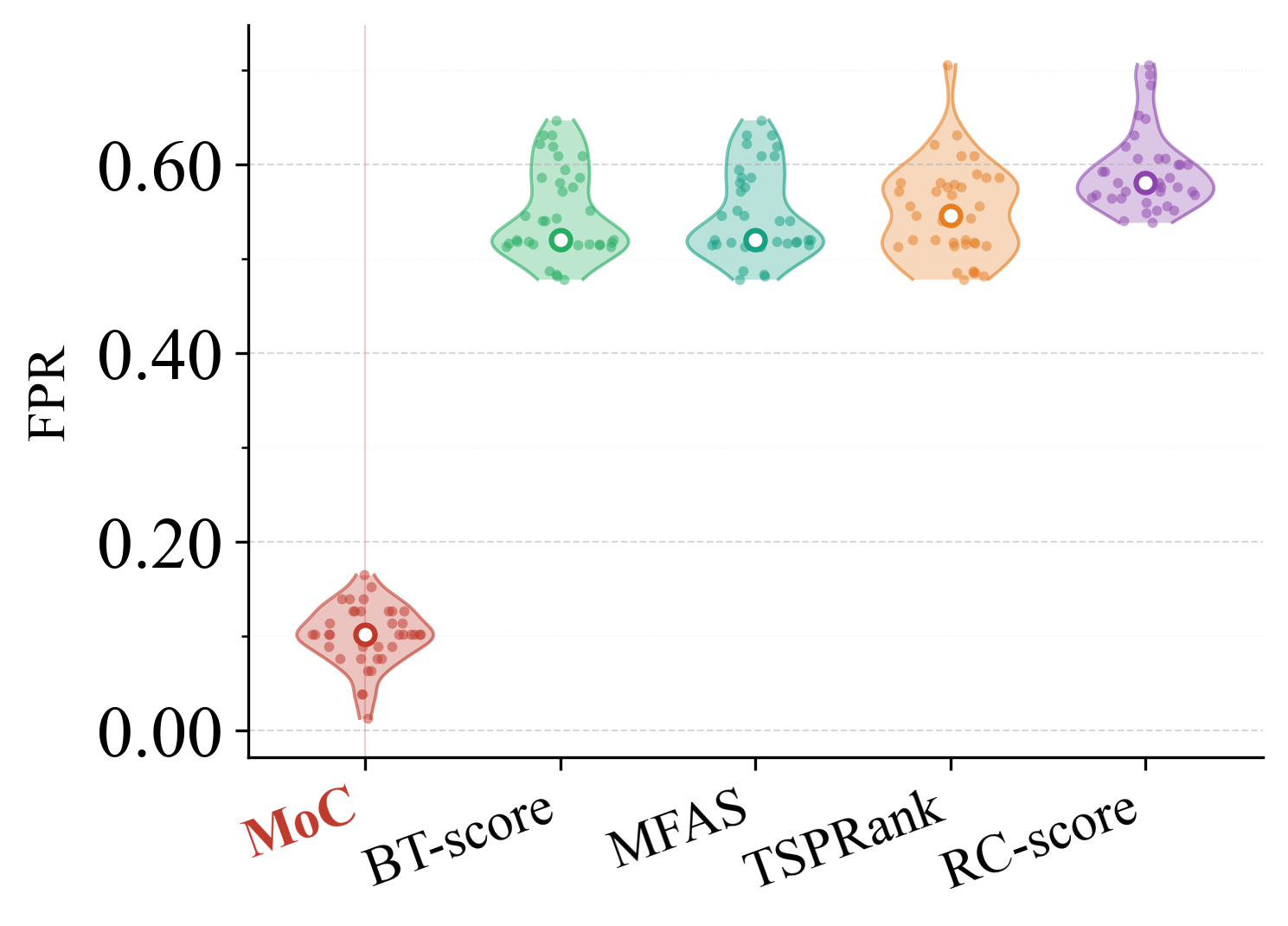}
    \caption{}
\end{subfigure}

\caption{Comparison of metric distributions on the Road Safety network: $R^2$, SHD, and FPR.}
\label{fig:r2_comparison_road}

\end{figure}

We provide additional real-human elicitation results in Figure~\ref{fig:r2_comparison_road} corresponding to Section~\ref{sec:real_exper}. These results complement the main-text analysis by further evaluating how the graphs recovered from individual human judgments deviate from the reference network.

\section{Implementation Details}
\label{app:implementation}

This section collects implementation details that are omitted from the main text for clarity and reproducibility. All experiments were lightweight and were run on a standard CPU workstation without requiring specialized hardware such as GPUs or large-scale compute clusters.

\subsection{Hyperparameters and Defaults}
\label{app:hyperparams}

All numerical safeguards and iteration limits in MOC are fixed across experiments. For the reported adaptive results, we tune only four fitting hyperparameters using Bayesian optimization: the initial poor-fit threshold $w_{\mathrm{init}}$, the LASSO regularization strength $\lambda$, the robust weighting scale $\eta$, and the oversampling ratio $\rho$.

\begin{table}[!h]
\centering
\caption{Bayesian-optimization search space and fixed numerical settings used in MOC.}
\label{tab:hyperparams}
\begin{tabular}{lll}
\toprule
\textbf{Quantity} & \textbf{Value / range} & \textbf{Role} \\
\midrule
$w_{\mathrm{init}}$ & $[0.01,0.9]$ & Initial poor-fit threshold \\
$\lambda$ & $[0.01,5.0]$ & LASSO regularization strength \\
$\eta$ & $[0.1,2.5]$ & Robust IRLS weighting scale \\
$\rho$ & $[1.0,2.0]$ & Oversampling ratio for OLS refit \\
\midrule
$T_1$ & $1000$ & Maximum Phase~I IRLS iterations \\
$T_2$ & $100$ & Maximum Phase~II refinement iterations \\
Phase~I tolerance & $10^{-6}$ & Stopping tolerance for potential changes \\
Phase~II $\epsilon$ & $10^{-16}$ & Numerical stabilizer in responsibility weights \\
Node-coherence tolerance & $10^{-6}$ & Ordering tolerance in node-coherence checks \\
Minimum component strength & $10^{-3}$ & Threshold for removing weak components \\
\bottomrule
\end{tabular}
\end{table}

\paragraph{Bayesian optimization.}
Table~\ref{tab:hyperparams} summarizes the four tuned hyperparameters and all fixed numerical settings used in MOC. The Bayesian-optimization search space includes only $w_{\mathrm{init}}$, $\lambda$, $\eta$, and $\rho$; all other quantities are fixed across experiments. The optimization objective is the mixture BIC computed from the fitted component potentials. For the noise-robust experiments~\ref{fig:five_methods_metrics}, BO is run separately for each noise level, with the objective averaged over five independent noise realizations.

\paragraph{Fixed implementation settings.}
The fixed settings in Table~\ref{tab:hyperparams} are used consistently across all experiments. Phase~I uses LASSO initialization, IRLS refinement, and an OLS refit on the top $\lceil \rho |V| \rceil$ weighted observations, with stopping based on changes in the component potential vector. Phase~II uses leverage-adjusted residual responsibilities, node-coherence checks, and weak-component pruning. It runs for at most $T_2=100$ iterations.

\subsection{Evaluation Metrics}
\label{app:metrics}

We evaluate causal ordering and graph recovery using four metrics: topological divergence $D_{\mathrm{top}}$, Recall, False Positive Rate (FPR), and Structural Hamming Distance (SHD). The first metric measures the quality of the recovered causal order, while the remaining three evaluate edge-level graph recovery.

\begin{definition}[Topological Ordering]
Given a directed graph $G=(V,E)$, a topological ordering $\pi$ is a linear ordering of the vertices such that, for every directed edge $(v_i,v_j)\in E$, node $v_i$ appears before node $v_j$ in the order, i.e., $\pi_i < \pi_j$.
\end{definition}

\begin{definition}[Topological Divergence]
Given an estimated order $\hat{\pi}$ and a ground-truth adjacency matrix $\mathbf{A}$, the topological divergence is defined as
\begin{equation}
D_{\mathrm{top}}(\hat{\pi}, \mathbf{A})
=
\sum_{i=1}^{m}
\sum_{j:\hat{\pi}_i > \hat{\pi}_j}
A_{ij},
\end{equation}
where $A_{ij}=1$ if there is a directed edge from node $i$ to node $j$ in the ground-truth graph, and $A_{ij}=0$ otherwise. This metric counts the number of ground-truth edges that are inconsistent with the estimated topological order $\hat{\pi}$.
\end{definition}

\paragraph{Precision}
Let $E_{\mathrm{GT}}$ denote the set of ground-truth directed edges and $E_{\mathrm{Pred}}$ denote the set of predicted directed edges. Precision measures the fraction of predicted edges that are correct:
\begin{equation}
\mathrm{Precision}
=
\frac{\lvert E_{\mathrm{GT}} \cap E_{\mathrm{Pred}} \rvert}
{\lvert E_{\mathrm{Pred}} \rvert}.
\end{equation}

\paragraph{False Positive Rate}
False Positive Rate measures the fraction of nonexistent directed edges that are incorrectly included in the estimated graph:
\begin{equation}
\mathrm{FPR}
=
\frac{\lvert E_{\mathrm{Pred}} \setminus E_{\mathrm{GT}} \rvert}
{m(m-1)-\lvert E_{\mathrm{GT}} \rvert},
\end{equation}
where $m$ is the number of nodes. The denominator is the number of directed edges that are absent from the ground-truth graph, excluding self-loops.

\paragraph{Structural Hamming Distance}
Structural Hamming Distance measures the number of edge additions, deletions, and reversals required to transform the estimated graph into the ground-truth graph: 
\begin{equation}
\mathrm{SHD}
=
\lvert E_{\mathrm{Pred}} \setminus E_{\mathrm{GT}} \rvert
+
\lvert E_{\mathrm{GT}} \setminus E_{\mathrm{Pred}} \rvert
-
\lvert E_{\mathrm{rev}} \rvert,
\end{equation}
where
$E_{\mathrm{rev}}
=\{(u,v)\in E_{\mathrm{GT}}:
(u,v)\notin E_{\mathrm{Pred}},
(v,u)\in E_{\mathrm{Pred}}\}$.
The first two terms count each reversed edge twice;
subtracting $\lvert E_{\mathrm{rev}}\rvert$ ensures that each reversal contributes a single error.

\paragraph{Recall}
Recall measures the fraction of ground-truth directed
edges correctly recovered by the predicted graph:
\begin{equation}
\mathrm{Recall}
=
\frac{|E_{\mathrm{GT}} \cap E_{\mathrm{Pred}}|}
{|E_{\mathrm{GT}}|}.
\end{equation}

\section{Human Experiment Details}
\label{sec:human}

This section provides additional details on the real-world human elicitation study used in Section~\ref{sec:real_exper}. 
The study was designed to evaluate whether \textbf{MOC} remains useful when pairwise causal judgments are produced by human participants rather than by the synthetic chain-based rating model used in simulation. 
In this setting, responses may reflect incomplete domain knowledge, indirect causal associations, uncertainty about direct versus upstream causal effects, and occasional spurious pairwise beliefs.

\paragraph{Study protocol}
The human elicitation study was conducted on two Bayesian networks: the Asia network and the Road Safety network. The Asia network contains 8 variables and 8 directed edges, while the Road Safety network contains 10 variables and 11 directed edges. For each network, participants were asked to provide pairwise causal assessments for a fixed set of queried variable pairs.

For each queried pair \((u,v)\), the participant was asked whether \(u\) is causally upstream of \(v\), whether \(v\) is causally upstream of \(u\), or whether no causal relationship is perceived between the two variables. 
Each response was recorded as a signed numerical score in \([-10,10]\), where the sign indicates the perceived causal direction and the magnitude indicates the participant's confidence. A positive score indicates that the participant judged \(u\) to be causally upstream of \(v\), a negative score indicates the reverse direction, and a score of zero indicates that the participant did not perceive a causal relation or did not have sufficient evidence to determine one.

\paragraph{Participants}
A total of 37 participants completed the study. 
Participants were recruited through an online survey. 
Some participants reported prior exposure to causal inference, Bayesian networks, medical reasoning, transportation safety, or related topics. 
No personally identifiable information was collected. 
The study was reviewed under an IRB-exempt protocol because it involved minimal risk and anonymous responses.

\paragraph{Query design and randomization}
Participants received the same scoring instructions before answering the questions for each network. They were instructed to use positive scores when they believed the first variable was causally upstream of the second variable, negative scores when they believed the reverse direction was more plausible, and zero when they believed there was no causal relation or insufficient evidence. To reduce ordering effects, the queried pairs were presented in random order.

\section{Related Work}

\subsection{Evolution of Bayesian Network Structure Learning}
The history of structure learning for Bayesian networks is characterized by a progression from simple heuristic searches to complex continuous optimization and hybrid frameworks. Understanding this evolution is critical for situating the role of expert knowledge and latent mixture modeling in the current state of the art.

\subsubsection{Classical Paradigms: Constraint, Score, and Hybrid}
Traditionally, structure learning has been divided into three primary categories: constraint-based, score-based, and hybrid methods \citep{kitson2023survey, spirtes2001causation, pearl2000causality}. Constraint-based methods, such as the PC and FCI algorithms, rely on statistical tests of conditional independence to infer the structure of the graph \citep{spirtes2001causation, kitson2023survey}. These algorithms typically begin with a complete undirected graph and iteratively remove edges between variables that are shown to be independent given some conditioning set. While these methods provide asymptotic guarantees under the assumption of faithfulness, meaning that all conditional independencies in the data are represented in the graph, they are highly sensitive to errors in individual independence tests \citep{spirtes2001causation, kitson2023survey}. A single false negative in a conditional independence test can lead to the deletion of a crucial causal link, which then propagates errors through the orientation phase of the algorithm \citep{kitson2023survey}.

Score-based methods approach structure learning as a global optimization problem \citep{chickering2002optimal, kitson2023survey}. Algorithms in this category, such as Hill-Climbing (HC) and Greedy Equivalence Search (GES), define a scoring function—most commonly the Bayesian Information Criterion (BIC) or the Bayesian Dirichlet equivalent (BDe) score—and search the space of Directed Acyclic Graphs (DAGs) to find the structure that maximizes the score \citep{chickering2002optimal, kitson2023survey, heckerman1995learning}. The GES algorithm is particularly notable for its two-phase approach: a forward phase that adds edges to increase the score until a local maximum is reached in the space of Markov Equivalence Classes, followed by a backward phase that removes unnecessary edges \citep{chickering2002optimal}. While score-based methods are generally more robust to noise than constraint-based methods, they suffer from the combinatorial explosion of the search space, which grows superexponentially with the number of variables, as described by the recurrence relation: $f(d) = \sum_{i=1}^d (-1)^{i-1} \binom{d}{i} 2^{i(d-i)} f(d-i)$, where $f(d)$ is the number of DAGs with $d$ nodes \citep{kitson2023survey}. This growth makes exact search methods like GOBNILP, which uses Integer Linear Programming, computationally infeasible for networks beyond a few dozen nodes \citep{kitson2023survey}.

Hybrid methods attempt to combine the strengths of both paradigms \citep{tsamardinos2006max, kitson2023survey}. The Max-Min Hill-Climbing (MMHC) algorithm is the most prominent example, using a local constraint-based search (MMPC) to identify the candidate parents and children of each node, thereby pruning the search space before performing a global score-based hill-climbing search \citep{tsamardinos2006max, kitson2023survey}.

\subsubsection{The Shift to Continuous Optimization}
Early optimization-based approaches learned sparse Gaussian Bayesian networks from observational data by jointly estimating regression coefficients under structural regularization.
Huang et al.~\citep{huang2012sparse} proposed Sparse Bayesian Network (SBN) learning, combining regression loss with a $\ell_1$ sparsity penalty and a directed-path-based acyclicity penalty, optimized using block coordinate descent. This work provides an early example of estimating the network structure through penalized optimization over edge coefficients. Subsequently, Zheng et al.~\citep{zheng2018dags} introduced NOTEARS, which characterizes acyclicity through the smooth and exact equality constraint $h(W)=\operatorname{tr}(\exp(W\circ W))-d=0$ with $\circ$ denoting the Hadamard product. This formulation enables standard numerical solvers to optimize over weighted adjacency matrices while enforcing acyclicity, advancing the continuous optimization approach to DAG structure learning. This breakthrough allowed for the integration of structural causal models with deep learning architectures, such as DAG-GNN, which utilizes variational autoencoders to capture complex nonlinear causal relationships \citep{yu2019dag}. Despite their elegance, continuous methods are susceptible to local minima and may struggle with ``ill-conditioning" when the acyclicity constraint is enforced too aggressively in the early stages of training \citep{zheng2018dags, yu2019dag}. Recent further advancement includes \cite{feng2026structure} a structure--magnitude separation framework with multi-scale normalized closure signals for more stable acyclicity enforcement.

\begin{table}[h!]
\centering
\resizebox{\linewidth}{!}{
\begin{tabular}{@{}llll@{}}
\toprule
Algorithm Paradigm & Seminal Algorithms & Key Advantage & Major Limitation \\
\midrule
Constraint-based & PC, FCI, IC* & Asymptotic correctness & High sensitivity to CI test errors \\
Score-based & GES, Hill-Climbing & Robustness to noise & Superexponential search space \\
Hybrid & MMHC, H2PC & Efficiency in search & Pruning can miss weak edges \\
Continuous & NOTEARS, DAG-GNN & Differentiable optimization & Susceptibility to local minima \\
\bottomrule
\end{tabular}
}
\caption{Comparison of causal structure learning paradigms.}
\label{tab:causal_paradigms}
\end{table}

\subsection{Elicitation and Formalization of Expert Knowledge}
In many practical settings, particularly in medicine and engineering, the limitations of observational data necessitate the elicitation of domain knowledge from experts to guide or even define the causal structure \citep{ohagan2019expert, xiao2018optimal, amirkhani2016exploiting}.

\subsubsection{Protocols for Structured Elicitation}
Expert elicitation is a principled methodology for capturing subjective beliefs under uncertainty \citep{ohagan2019expert}. Protocols such as SHELF (Sheffield Elicitation Framework) have been developed to mitigate psychological biases, such as anchoring (the tendency to rely too heavily on the first piece of information offered) and overconfidence (the tendency to provide overly narrow uncertainty intervals) \citep{ohagan2019expert}. In the context of causal graphs, elicitation methods range from direct graphical construction using tools like "Loopy" to sequential pairwise querying based on interventional theory \citep{tatlidil2025comparison, sloman2015causality}.

A critical study by Tatlidil et al. (2025) compared these two primary elicitation methods:
\begin{itemize}
    \item \textbf{The Intervention Method:} Based on the "make-a-difference" view of causality proposed by Woodward (2003), this method asks experts a series of counterfactual questions: "If you removed part A, would part B still perform its function?" \citep{tatlidil2025comparison, woodward2003making}.
    \item \textbf{The Drawing Method:} This method allows experts to consider the system at a global level by drawing directed arrows between nodes in a graphical interface \citep{tatlidil2025comparison}.
\end{itemize}
Results indicated that while the intervention method scales poorly ($O(d^2)$ queries), it yields significantly higher discrimination ($d'$) and accuracy because it forces a systematic, local evaluation of every potential relationship, whereas the drawing method often leads to the omission of relevant causal links \citep{tatlidil2025comparison}.

\subsubsection{Incorporating Subjective Beliefs as Constraints}
Once elicited, expert knowledge is typically integrated into the structure learning process as either hard or soft constraints \citep{amirkhani2016exploiting, wang2026robust}. Hard constraints involve pre-specifying edge existence (whitelisting) or absence (blacklisting) \citep{kitson2023survey, amirkhani2016exploiting}. For example, in a medical network, one might blacklist an edge from "Lung Cancer" to "Smoking," as the temporal and biological laws of the domain forbid an outcome from causing its well-established risk factor \citep{spiegelhalter1993bayesian, amirkhani2016exploiting}. Whitelisting, conversely, forces the algorithm to include specific edges, effectively reducing the search space and ensuring the resulting model conforms to known physical laws \citep{amirkhani2016exploiting}.

Soft constraints are more flexible and are often incorporated through the prior distribution in a Bayesian framework \citep{mukherjee2008network, heckerman1995learning}. Mukherjee and Speed  introduced informative priors that capture beliefs about network features, such as edge probabilities, degree distributions, and sparsity \citep{mukherjee2008network}. In score-based methods, the BDe score allows the inclusion of a prior graph $G_p$, where the score is penalized based on the structural Hamming distance (SHD) between the candidate graph and $G_p$ \citep{kitson2023survey}.

However, a fundamental problem with these constraint-based approaches is their reliance on the assumption that expert knowledge is ``perfect'' \citep{wang2026robust}. In reality, experts often provide flawed priors, containing overlooked true causal edges or erroneously introduced spurious ones \citep{wang2026robust}. Recent ``resilient'' approaches, such as the RoaDs framework, attempt to mitigate these errors by using a surrogate model to dynamically learn the weights of imperfect constraints based on the alignment between the expert's prior and the observational data distribution \citep{wang2026robust, chen2025mitigating}.

\subsection{Psychological Validity of the MOC Framework}
The central thesis of the Mixture-of-Chains framework is that traditional structure learning assumes a global representation that is fundamentally at odds with human causal cognition. To understand the MOC's significance, we must examine the cognitive hallmarks of human causal thought.

\subsubsection{Hallmarks of Causal Reasoning: Mechanism, Narrative, and Simulation}
Sloman and Lagnado (2015) identified three pillars of human causal reasoning that distinguish it from the purely probabilistic tracking of events \citep{sloman2015causality}. First is the role of \textbf{mechanism} \citep{sloman2015causality}. Humans represent causal relations not just as statistical dependencies but as physical or abstract mechanisms that transmit force from a cause to an effect \citep{sloman2015causality}. This belief in mechanism leads to ``causal transitivity'', i.e., if an expert understands the mechanism by which $A \rightarrow B$ and $B \rightarrow C$, they automatically infer $A \rightarrow C$ \citep{lagnado2021explaining, sloman2015causality}. This encourages the organization of knowledge into discrete pathways or ``causal islands'' where mechanisms are thought to be bounded \citep{sloman2015causality}.

Second is the role of \textbf{narrative} \citep{sloman2015causality}. Humans are storytelling animals who make sense of complex evidence by constructing stories that link events sequentially \citep{pennington1992explaining, lagnado2021explaining}. The "Story Model" for juror decision-making posits that jurors do not calculate the joint probability of all evidence; rather, they construct a narrative of what happened and evaluate its "fit"—its completeness, consistency, and plausibility \citep{pennington1992explaining}. These narratives are structurally similar to directed chains \citep{sloman2015causality, lagnado2021explaining}. 

Third is \textbf{mental simulation} \citep{sloman2015causality}. When asked about a causal relationship, humans perform a mental "run-through" of the process, simulating how a change in the cause propagates to the effect \citep{sloman2015causality, lagnado2021explaining}. This simulation is inherently time-ordered and sequential, further reinforcing the chain-like structure of elicited knowledge \citep{sloman2015causality}.

\subsubsection{The Local Computation Model and Global Inconsistency}
The ``Local Computations'' (LC) model proposed by Fernbach and Sloman (2009) provides an explanation for the global inconsistency often observed in expert judgments \citep{fernbach2009causal}. The LC model suggests that human belief updates are made locally rather than globally \citep{fernbach2009causal}. When presented with new information about a causal link, people update their confidence in that specific link without necessarily propagating the change across the entire network to ensure global consistency \citep{fernbach2009causal, lagnado2021explaining}.

This localism has profound implications for structure learning. If an expert is queried on all pairs in a 10-node network, they may provide a set of judgments that are locally coherent within specific narratives but globally inconsistent, resulting in cycles or transitivity violations when aggregated as a single set of constraints \citep{vashishtha2025causal, tatlidil2025comparison}. Mixture-of-Chains addresses this by explicitly modeling the presence of multiple, locally consistent latent narratives, rather than assuming a single global hierarchy \citep{zilber2023imbalanced}.

\subsection{The Latent Causal Potential Model and Ranking Paradigms}
The mathematical backbone of MOC is the latent causal potential model, which draws some relevance from the field of rank aggregation. In what follows we provide a review of related works.

\subsubsection{Potential Models and Bradley-Terry-Luce}
The task of transforming pairwise comparisons into a structured order is a classical problem in social choice and sports analytics \citep{negahban2017rank, bradley1952rank}. The Bradley-Terry-Luce (BTL) model assumes that each item $i$ has a latent score or "worth" $\lambda_i$, and the probability of item $i$ beating item $j$ is given by: $P(i > j) = \frac{\lambda_i}{\lambda_i + \lambda_j} = \frac{e^{\phi_i}}{e^{\phi_i} + e^{\phi_j}}$, where $\phi_i$ represents the latent potential \citep{bradley1952rank, negahban2017rank, hunter2004mm}. In the causal context, Xiao et al. (2018) reframed this by modeling numerical causal ratings $y$ as noisy observations of the difference between latent causal potentials $\phi_i$ and $\phi_j$: $y = B\phi + \epsilon$, where $B$ is the incidence matrix of the comparisons and $\epsilon$ is judgment noise \citep{xiao2018optimal}. Larger potentials correspond to nodes that are "upstream" in the causal hierarchy \citep{xiao2018optimal, vashishtha2025causal}. This approach is fundamentally superior to edge-based voting because it identifies a consistent ordering of all nodes, which naturally guarantees that any graph constructed from this ordering will be a DAG \citep{xiao2018optimal, chickering2002optimal}.

\subsubsection{Rank Centrality and Spectral Methods}
A powerful algorithm for estimating these potentials is Rank Centrality (RC), which interprets pairwise comparisons as a random walk on a graph where nodes are variables and edges represent comparisons \citep{negahban2017rank}. The stationary distribution of this random walk provides the scores for the items \citep{negahban2017rank}. Rank Centrality has been shown to provide consistent estimates under the BTL model with near-optimal sample complexity, provided the comparison graph is sufficiently connected \citep{negahban2017rank}. However, RC—like other global ranking methods—assumes a single stationary distribution, which is insufficient for heterogeneous expert data \citep{negahban2017rank, zilber2023imbalanced}.

\subsection{Modeling Heterogeneity: Mixture Models and Imbalanced Regression}
When expert data comes from multiple sources or reflects multiple narratives, a single potential vector is no longer appropriate. We must instead consider a mixture of linear potential models \citep{zilber2023imbalanced, bjorkman2025incorporating}.

\subsubsection{Mixed Linear Regression (MLR)}
The Mixture-of-Chains framework can be viewed as a specialized application of Mixed Linear Regression (MLR), where the observed vector $y_i$ is generated from one of $K$ unknown linear models: $y_i = x_i^\top \phi_{z_i} + \epsilon_i, \quad z_i \in \{1, \dots, K\}$, where $z_i$ is a latent variable indexing the mixture component (narrative) responsible for the $i$-th judgment \citep{zilber2023imbalanced}. Traditional MLR solvers, such as the Expectation-Maximization (EM) algorithm, often struggle when the components are imbalanced—i.e., when some causal narratives are supported by many more judgments than others \citep{zilber2023imbalanced}. The Mix-IRLS algorithm, introduced by Zilber and Nadler (2023), addresses this by sequentially extracting components using tools from robust regression, a strategy adopted by the MOC-Adaptive algorithm to identify latent causal chains \citep{zilber2023imbalanced}.

\subsubsection{Causal Mixture Models (CMM)}
In more advanced settings, researchers have proposed Causal Mixture Models (CMMs) that integrate mixture modeling directly into score-based causal discovery \citep{bjorkman2025incorporating}. Unlike standard mixture models that cluster the data points, CMMs model the causal mechanisms themselves as mixtures, allowing for different causal structures to exist across latent subgroups of the population \citep{bjorkman2025incorporating}. The Mixture-of-Chains framework applies this principle to the space of expert beliefs, discovering the "subpopulations" of reasoning patterns that exist within the elicited dataset.

\subsection{The Role of Large Language Models in Causal Discovery}
The year 2024 has seen a surge of research exploring the causal capabilities of Large Language Models (LLMs) such as GPT-4, Llama 3, and Claude \citep{ban2023causal, kiciman2024causal}.

\subsubsection{LLMs as Expert Proxies}
LLMs possess a broad, albeit shallow, knowledge of causal relationships derived from their massive training corpora \citep{ban2023causal, kiciman2024causal}. Recent studies have shown that LLMs can accurately identify causal directions in standard benchmarks like the Asia or Sachs networks \citep{ban2023causal, vashishtha2025causal}. For instance, the ALCM framework uses an LLM to post-hoc adjust a data-driven causal graph, providing logical justifications for edge removals or reversals \citep{ban2023causal}.

However, LLMs are "imperfect experts" \citep{vashishtha2025causal}. They are prone to "causal hallucinations," where they invent relationships that do not exist, and they frequently struggle to distinguish between direct and indirect causal effects when queried with simple pairwise prompts \citep{vashishtha2025causal, ban2023causal}. Vashishtha et al. (2025) demonstrated that while pairwise prompting leads to multiple cycles in LLM output, querying for "causal order" using a triplet-based prompting strategy (where an auxiliary variable is added to every pair) significantly increases robustness and ensures acyclicity \citep{vashishtha2025causal}.

\subsubsection{Evaluation and Data Leakage Concerns}
A critical challenge in LLM-based causal discovery is the risk of "dataset leakage" \citep{kiciman2024causal}. Many standard causal benchmarks, such as the Sachs protein network, are prominently featured in the scientific literature used to train these models. Consequently, high performance on these benchmarks may reflect memorization rather than genuine causal reasoning \citep{kiciman2024causal}. Position papers have called for the development of new, "science-grounded" benchmarks that involve novel variables and complex distributions to accurately measure the reasoning capabilities of generative AI \citep{kiciman2024causal}.

The Mixture-of-Chains framework provides a mechanism to ground LLM outputs. By modeling LLM-generated judgments as a mixture of chains, we can identify the most consistent and robust reasoning patterns within the model's output, filtering out the "noise" of hallucinations and memorized artifacts.

\subsection{Strategic Synthesis: Bridging Human Knowledge and Causal Graph Discovery}

The synthesis of these diverse research threads, including structure learning, cognitive psychology, rank aggregation, and LLMs, leads to several overarching insights. First, the limitation of traditional causal discovery is not merely statistical but representational. By forcing causal knowledge into a single, global DAG or total ordering, researchers ignore the fundamental narrative and local nature of human thought \citep{sloman2015causality, lagnado2021explaining}. The Mixture-of-Chains framework is the first to explicitly align the mathematical structure of the structure learning algorithm with the psychological structure of its data source \citep{zilber2023imbalanced, xiao2018optimal}.

Second, the future of the field is increasingly ``hybrid''. The Kitson (2023) survey and subsequent work suggest that neither purely data-driven nor purely expert-driven methods are sufficient for complex systems \citep{kitson2023survey, wang2026robust}. The most robust results are obtained when observational data is used to falsify or refine expert-generated structures \citep{vashishtha2025causal, wang2026robust}. Frameworks like MOC-Adaptive, which can extract "clean" causal narratives from ``messy'' human inputs, serve as the critical first step in this pipeline, providing a high-quality structural prior that observational data can then validate \citep{zilber2023imbalanced, wang2026robust}.

Third, the convergence of causal discovery and generative AI represents a double-edged sword. While LLMs provide an unprecedented volume of expert-like knowledge, they introduce new failure modes related to memorization and local inconsistency \citep{vashishtha2025causal}. Mathematical frameworks that treat judgments as structured observations within a mixture model, like MOC, are essential for sanitizing these AI-generated structures before they are used in high-stakes decision-making environments \citep{vashishtha2025causal, zilber2023imbalanced}.
A recent position paper advocates eliciting and aggregating partial causal knowledge from heterogeneous contributors \citep{lin2026causal}. Exploring how MOC can support such crowd-based causal learning workflows is a direction for
future work.

\section{Causal Graphs Used In Experiments}

\begin{figure}[t]
    \centering
    \includegraphics[width=1\linewidth]{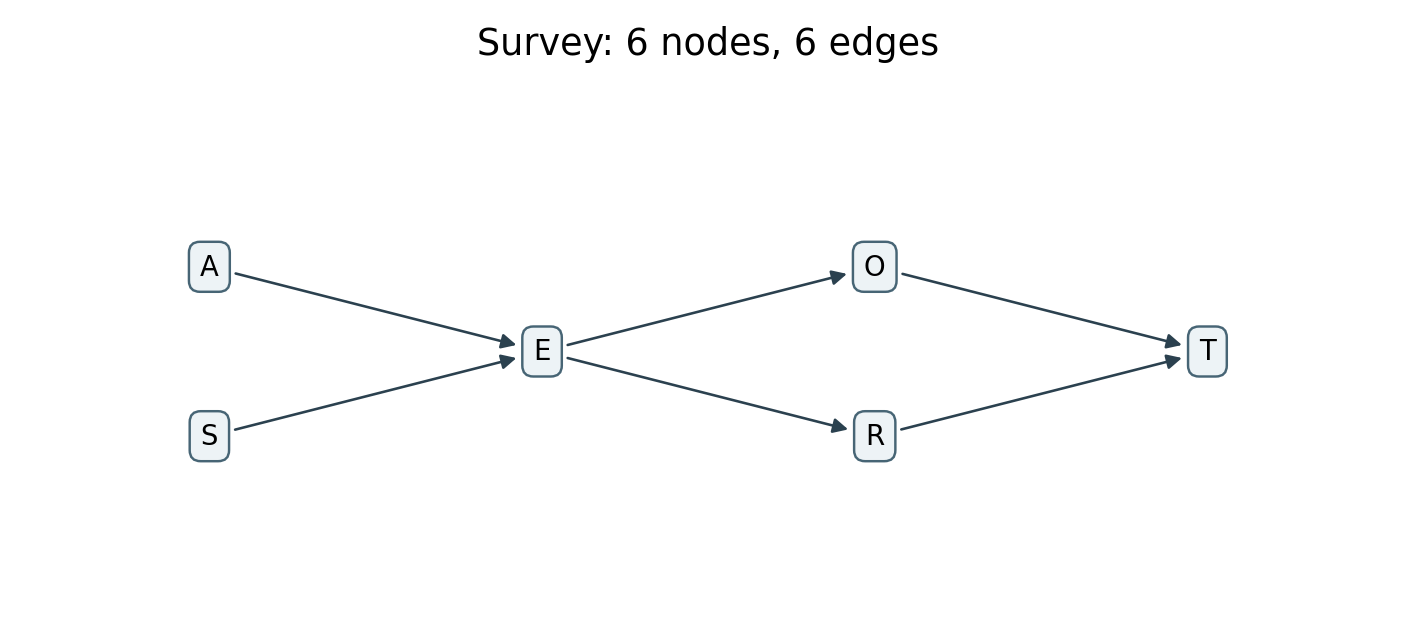}
    \caption{Survey Bayesian network}
    \label{fig:survey}
\end{figure}

\begin{figure}[t]
    \centering
    \includegraphics[width=1\linewidth]{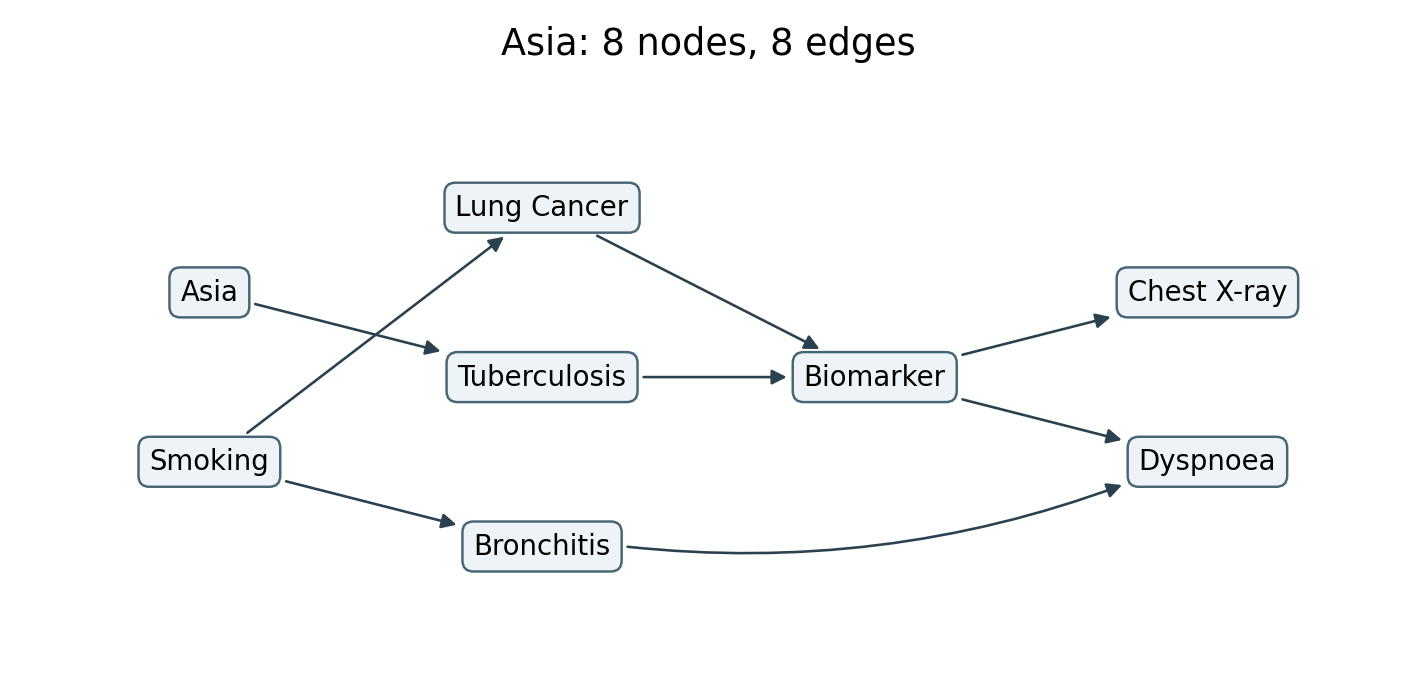}
    \caption{Asia Bayesian network}
    \label{fig:asia}
\end{figure}

\begin{figure}[t]
    \centering
    \includegraphics[width=1\linewidth]{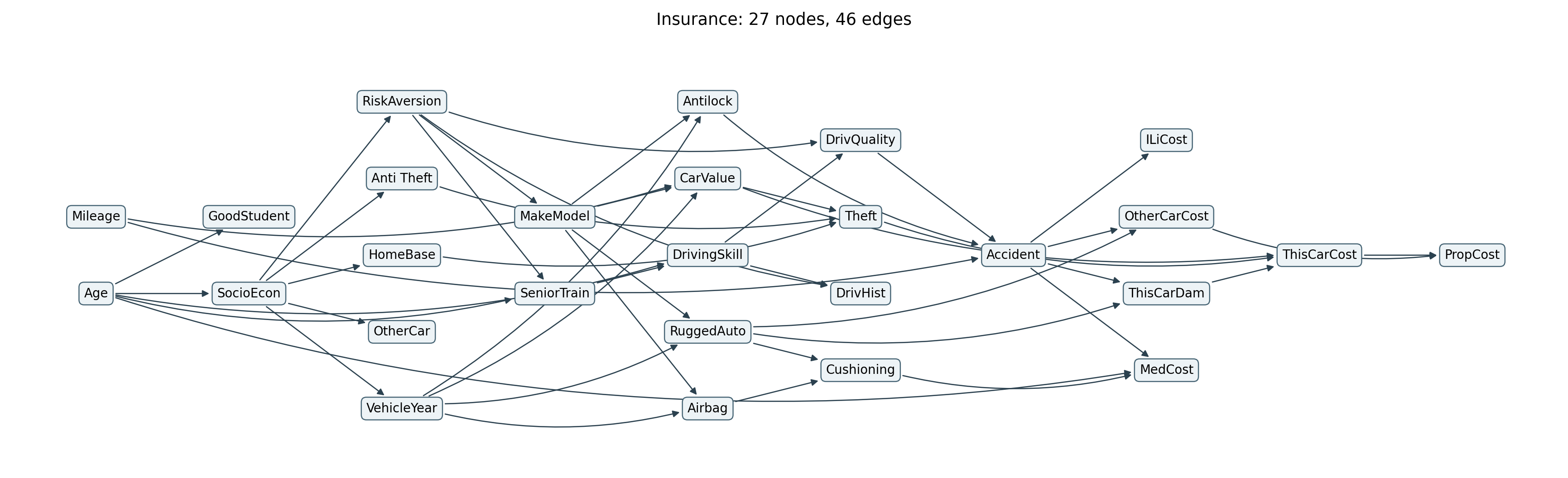}
    \caption{Insurance}
    \label{fig:insurance}
\end{figure}

\begin{figure}
    \centering
    \includegraphics[width=1\linewidth]{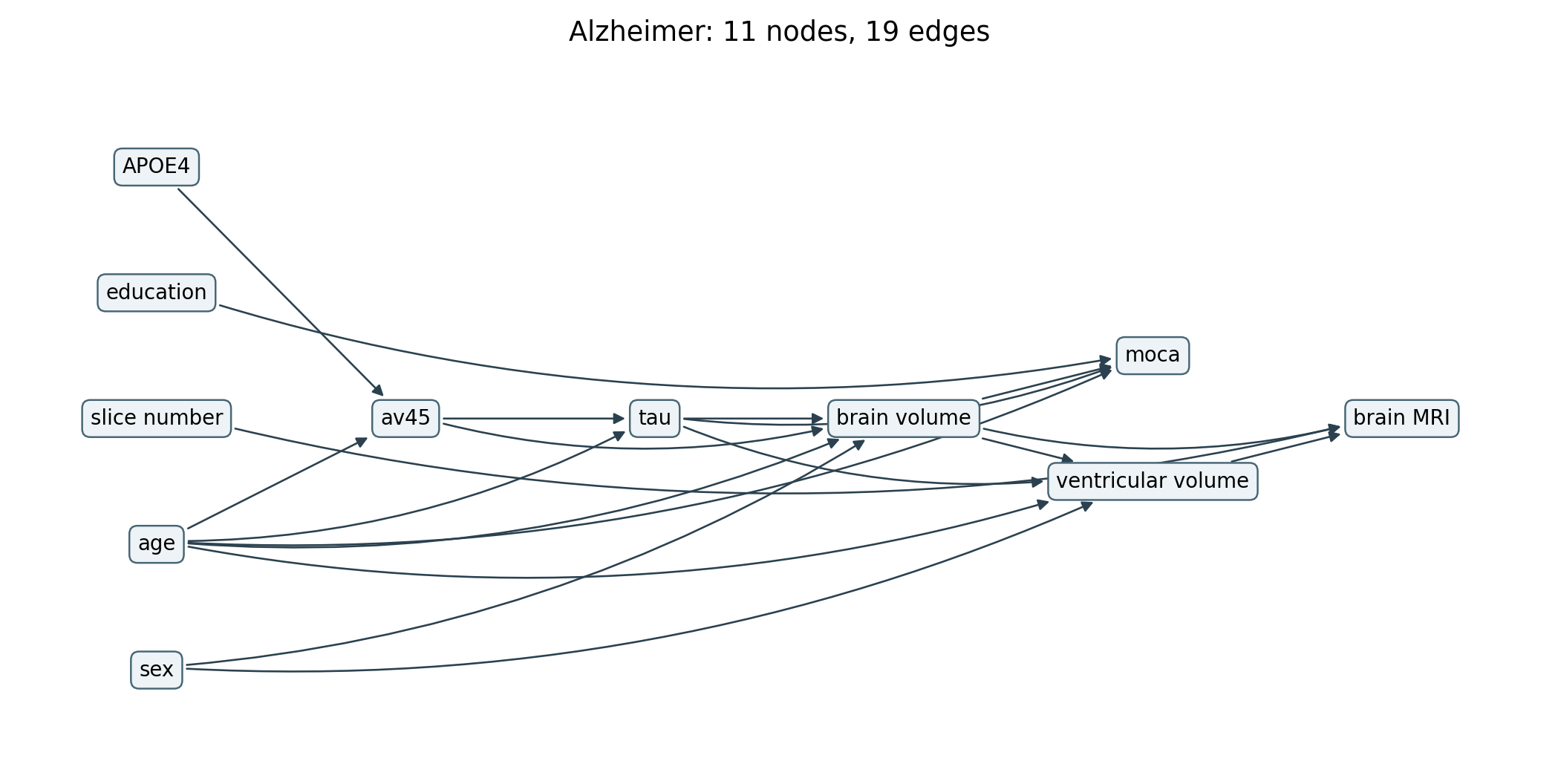}
    \caption{Alzheimer}
    \label{fig:alzheimer}
\end{figure}

\begin{figure}
    \centering
    \includegraphics[width=1\linewidth]{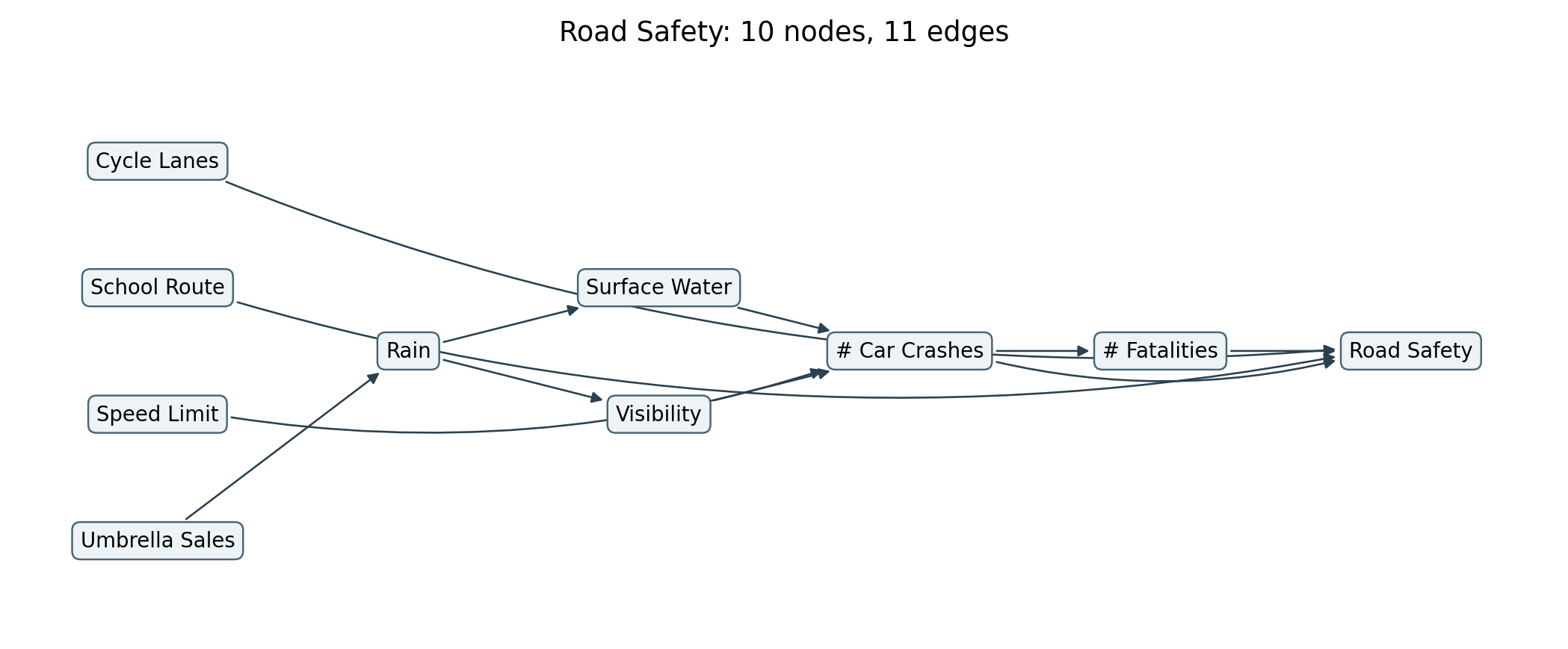}
    \caption{Road Safety}
    \label{fig:road_safety}
\end{figure}

\begin{figure}
    \centering
    \includegraphics[width=1\linewidth]{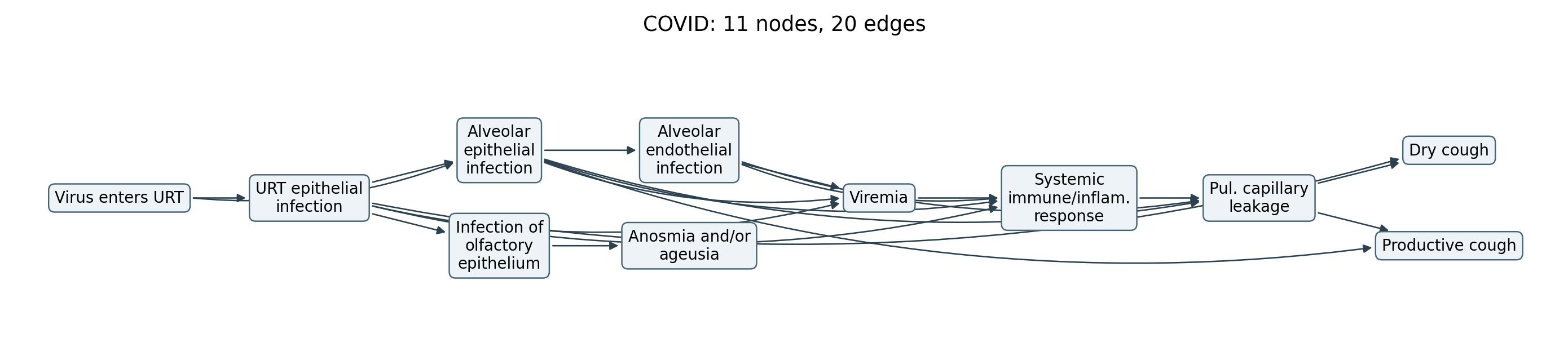}
    \caption{Covid}
    \label{fig:covid}
\end{figure}

\begin{figure}
    \centering
    \includegraphics[width=1\linewidth]{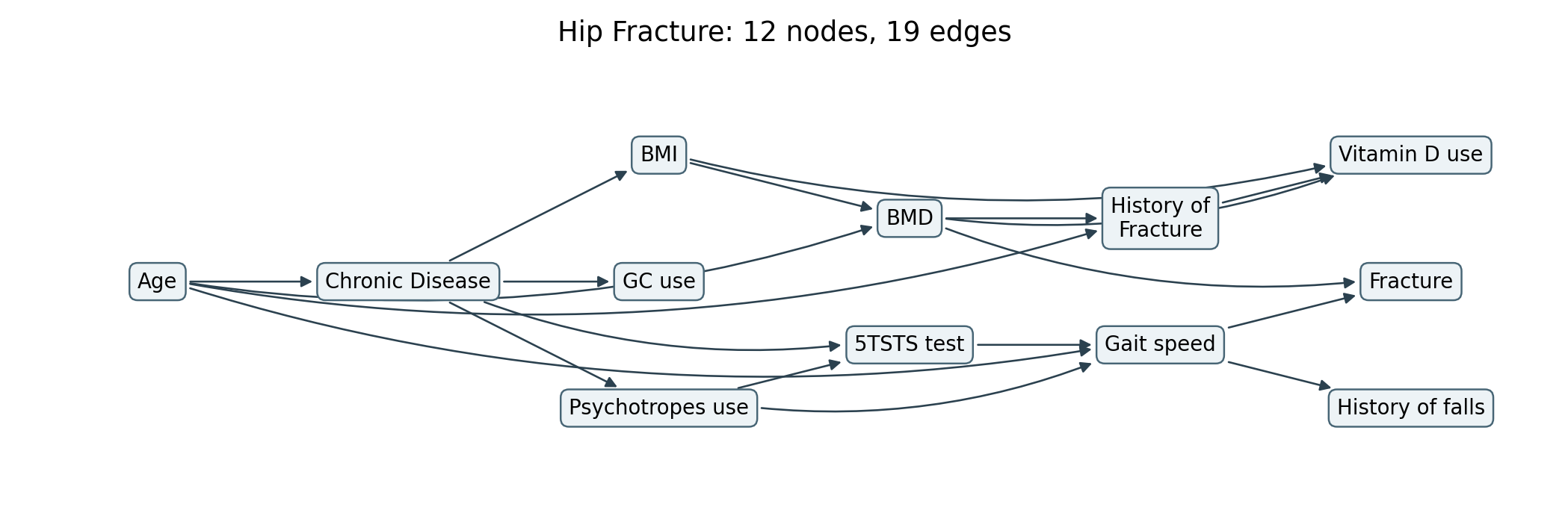}
    \caption{Hip Fracture}
    \label{fig:hip_fracture}
\end{figure}

Figures~\ref{fig:survey}, \ref{fig:asia}, and \ref{fig:insurance} show causal graphs from the BNLearn repository~\citep{scutari2021bayesian}, while Figures~\ref{fig:alzheimer}, \ref{fig:road_safety}, \ref{fig:covid}, and \ref{fig:hip_fracture} correspond to networks adopted from widely used benchmark studies.

\begin{table}[!h]
\centering
\caption{Benchmark Bayesian networks used in experiments}
\label{tab:networks}
\begin{tabular}{l l c c}
\toprule
\textbf{Network} & \textbf{Domain} & \textbf{Nodes ($d$)} & \textbf{Edges ($|\mathcal{E}|$)} \\
\midrule
Survey     & Survey response patterns & 6  & 6  \\ 
Asia        & Respiratory disease diagnosis & 8  & 8  \\
Road safety     & Road safety risk assessment & 10 & 11 \\
Hip Fracture   & Clinical risk factors for hip fracture in older women & 12 & 19 \\
Alzheimer       & Alzheimer’s disease progression modeling & 11 & 19\\
Covid       & Respiratory disease progression modeling & 11 & 20 \\
Insurance   & Car insurance risk assessment & 27 & 46 \\

\bottomrule
\end{tabular}
\end{table}

\end{document}